\documentclass[12pt]{article}
\usepackage[doublespacing]{setspace}
\usepackage{authblk}
\usepackage{amsfonts}
\usepackage{amssymb}
\usepackage{amsmath}
\usepackage{amsthm}
\usepackage{framed}
\usepackage{makecell}
\usepackage{adjustbox} % add in preamble
\usepackage{graphicx}
\usepackage{epstopdf} %
\usepackage{pdflscape}
\usepackage[skip=5pt]{caption}

\usepackage{placeins}
\usepackage{rotating}
\usepackage{subcaption}

\usepackage{enumitem}
\usepackage{geometry}
\usepackage{url}
\usepackage{orcidlink}
\usepackage{booktabs}

\usepackage{multirow}
\usepackage{booktabs}
\usepackage{array}
\usepackage{mdframed}
\usepackage{mathtools}
\usepackage{algorithm}  
\usepackage{algpseudocode}
\usepackage{array}
\usepackage{amsbsy}
\usepackage{longtable}
\usepackage{caption}
\usepackage{algorithm}
\usepackage{algpseudocode}
\usepackage{makecell}

\usepackage{xcolor}
\usepackage{xcolor}
\usepackage{tcolorbox}  % Make sure this package is loaded

\usepackage{float}
\usepackage{placeins}
\newcommand{\comblu}[1]{\textcolor{black}{#1}}

\tcbset{
  combbox/.style={
    colback=blue!5!white,
    colframe=blue!75!black,
    boxrule=0.8pt,
    arc=3pt,
    boxsep=5pt,
    left=4pt,
    right=4pt,
    top=4pt,
    bottom=4pt
  }
}

\begin{document} 

\begin{center}
   {\Large\bf 
   
    %From Shared Descriptors to Guaranteed Design: Multi-Property Inverse Molecular Design via ANN-MILP\\
   % One Model, Multiple Targets: An ANN-MILP-based Model for Mathematically Guaranteed Inverse Molecular Design\\
    %A Mathematically Guaranteed Framework for Simultaneous Multi-Property Inverse Molecular Design\\
   % From Shared Structure to Guaranteed Design: Multi-Property Inverse Molecular Design with ANN-MILP\\
   % From Shared Structural Information to Guaranteed Design: Multi-Property Inverse Molecular Design with ANN and MILP   
   Mathematically Guaranteed Multi-Property Inverse Molecular Design via Shared Representation and Mixed-Integer Linear Programming}
    
\end{center} 

\begin{center} 
Raveena Rai$^1$, 
Naveed Ahmed Azam\orcidlink{0000-0002-7941-3419}$^{1,4,*}$, 
Jianshen Zhu\orcidlink{0000-0002-1287-9572}$^2$,  
Kazuya Haraguchi\orcidlink{0000-0002-2479-3135}$^{3}$, %
Liang Zhao\orcidlink{0000-0003-0869-7896}$^4$, %\orcidID{0000-0003-0869-7896}
and  
Tatsuya Akutsu\orcidlink{0000-0001-9763-797X}$^5$ %\orcidID{0000-0001-9763-797X}
\end{center} 
\begin{center}
{\small 
$^1$Department of Mathematics, Quaid-i-Azam University, Islamabad 45320, Pakistan\\

$^2$Department of Information Science and Technology, Tokyo University of Science, Noda 278-8510, Japan\\

$^3$Department of Logistics and Information Engineering, Tokyo University of Marine Science and Technology, Tokyo 135-8533, Japan\\
%  \email{\{azam, zhujs, sjcao, ryota, haraguchi, nag\}@amp.i.kyoto-u.ac.jp}, \\

$^4$Graduate School of Advanced Integrated Studies in Human Survivability
(Shishu-Kan), Kyoto University, Kyoto 606-8306, Japan\\
%\email{liang@gsais.kyoto-u.ac.jp}  \and

$^5$Bioinformatics Center, Institute for Chemical Research, 
Kyoto University, Uji 611-0011, Japan\\
% \email{takutsu@kuicr.kyoto-u.ac.jp} 
raveenarai@math.qau.edu.pk,
azam@amp.i.kyoto-u.ac.jp, 
zhu\_js@rs.tus.ac.jp , 
haraguchi@kaiyodai.ac.jp, 
liang@gsais.kyoto-u.ac.jp, 
takutsu@kuicr.kyoto-u.ac.jp\\
$^*$Corresponding author

}
\end{center}

\begin{quote}  
{\bf Abstract}
Computational molecular design often requires candidate compounds to satisfy multiple molecular properties simultaneously, making multi-property inverse design an important but still under-explored problem. The few existing multi-property approaches are largely heuristic or generative and therefore do not provide mathematical guarantees of the \emph{optimality} and \emph{exactness} of the inferred compounds under the prescribed constraints and the learned model.
In this work, we propose a framework for simultaneous multi-property inverse molecular design that exploits the shared structural information of multiple molecular properties. The framework represents the target properties through a compact set of shared graph-theoretic descriptors and uses a single multi-output artificial neural network (ANN) for joint property prediction. The trained predictor is then embedded into a single mixed-integer linear programming (MILP) formulation to infer molecular graphs satisfying multiple target-property constraints with guaranteed optimality and exactness under the learned model. 
On 10,000 QM9 molecules spanning 17 properties and 157 property combinations of size up to 15, the approach yields compact shared representations of 15--50 descriptors and multi-output ANNs with an average coefficient of determination of 0.9172, close to 0.9404 obtained by independently trained single-property models. The MILP inverse-design formulation inferred molecular graphs satisfying the prescribed constraints for up to 15 target properties, with stable formulation size and practical computation times.
These findings show that compact shared representations enable mathematically guaranteed inverse molecular design with multiple properties under the learned model, offering a practical route toward constraint-driven multi-property molecular design. 
The source codes and experimental results are publicly available at \url{https://github.com/ku-dml/mol-infer/tree/master/Multi-property_ANN_MILP}.

	
	\end{quote}
	
%\clearpage
\section{Introduction}
The design of novel drug compounds is an important challenge in bioinformatics and cheminformatics, driving the search for new treatments for diverse diseases and more effective alternatives to existing drugs~\cite{lo2018machine, tetko2020big}.
Traditional laboratory techniques, such as spectrometry, chromatography, and calorimetry, provide accurate measurements but are often time-intensive and expensive, require specialized expertise, and are sensitive to experimental variation~\cite{zhao2017experimental, kipphardt2008metrology, hermans2022challenges}. To overcome these limitations, computational approaches have become increasingly important, enabling the rapid and cost-effective estimation of compound properties across large chemical datasets~\cite{kaneko2023molecular}.
Among these approaches, quantitative structure-property relationship (QSPR) models~\cite{cherkasov2014qsar} predict the biological or physicochemical properties of chemical compounds from their structural features, whereas inverse QSPR methods~\cite{skvortsova1993inverse, ikebata2017bayesian, miyao2016inverse} focus on identifying or generating compound structures that satisfy predefined property and structural requirements~\cite{ikebata2017bayesian, miyao2016inverse}.

Several studies have employed machine learning (ML) models within QSPR frameworks to predict physicochemical and biological properties of chemical compounds. Traditional machine learning methods, including random forest and XGBoost, have been widely applied to predict biological activities from molecular descriptors~\cite{wu2024machine}. Deep learning methods have further advanced molecular property prediction through graph neural networks that learn directly from molecular graph representations~\cite{jiang2024uncertainty}, recurrent neural networks that process SMILES-based molecular sequences~\cite{rao2024accelerating}, and transformer-based architectures that integrate molecular graph representations with geometric and multimodal molecular descriptors~\cite{jiao2024equivariant,zhao2025molecular}.

Similarly, recent advances in deep learning have significantly accelerated computational modeling of biological and chemical systems for inverse QSPR. A prominent example is AlphaFold~\cite{jumper2021highly, abramson2024accurate}, which achieves highly accurate protein structure prediction by effectively utilizing 3D spatial information. Despite this progress, the inference and design of small compounds remain important research challenges because such compounds play a fundamental role in drug discovery and related applications. Consequently, considerable research effort has been devoted to inverse QSPR methods for small-molecule design. Representative generative approaches include variational autoencoders~\cite{gomez2018automatic}, recurrent neural networks~\cite{segler2018generating,yang2017chemts}, grammar variational autoencoders~\cite{kusner2017grammar}, generative adversarial networks~\cite{de2018molgan}, and invertible flow-based models~\cite{shi2020graphaf}.
More recently, diffusion-based generative models have emerged as a powerful paradigm for molecular generation~\cite{huang2024dual,morehead2024geometry,zhang2025mg}. These methods have also been integrated with reinforcement learning to guide molecular generation toward compounds satisfying desired property and structural constraints~\cite{park2025mol,yuan20253d}.

%============================================================
% Motivation 1: the need for mathematical guarantees
%============================================================
Although these advances have significantly improved both molecular-property prediction and molecular generation, several important challenges remain for inverse molecular design. In particular, most existing inverse QSPR approaches rely on heuristic, probabilistic, or sampling-based generation mechanisms, and therefore generally do not provide mathematical guarantees of \emph{optimality} and \emph{exactness} with respect to the prescribed property and structural constraints~\cite{azam2021novel}.
Here, optimality refers to whether the inferred solution achieves the desired property value within the prescribed target range under the learned prediction model, whereas 
exactness refers to whether the inferred solution corresponds to a valid chemical graph that satisfies the prescribed structural constraints.
This limitation is closely related to the inherent complexity of the inverse compound design problem, which is NP-hard~\cite{akutsu2012inferring}. Moreover, many state-of-the-art prediction models rely on 3D molecular representations and geometric descriptors, which are often simulation-based and difficult to handle in the inverse setting.

 {A fundamentally different alternative is offered by the mol-infer framework~\cite{azam2021novel, shi2021inverse},
which combines graph-theoretic 2D descriptors and ML with mixed-integer linear programming (MILP) to infer chemical graphs with mathematically guaranteed optimality and exactness under the learned model.} It uses two MILP formulations: the first, $\text{MILP}_{\mathrm{ML}}$, simulates the computation of a trained ML model such as an artificial neural network (ANN) or linear regression, mapping a descriptor vector to a predicted property value. The second, $\text{MILP}_{\mathrm{Graph}}$, reconstructs an exact chemical graph whose descriptors are consistent with those inferred by $\text{MILP}_{\mathrm{ML}}$ while satisfying predefined structural constraints. Solving these two formulations simultaneously yields a feature vector and a corresponding chemical graph whose predicted property lies within a specified target interval. Crucially, if no feasible solution exists, the MILP infeasibility itself serves as a formal certificate that no chemical graph satisfying the given constraints exists~\cite{shi2021inverse}. Building on this foundation, the framework has been progressively extended: Shi et al.~\cite{shi2021inverse} and Zhu et al.~\cite{zhu2022method} extended it to cyclic compounds, Ido et al.~\cite{ido2024method} adapted it for polymer design, Batool et al.~\cite{batool2025unified} addressed aqueous solubility inference, and Zhu et al.~\cite{zhu2025toward} investigated environment-sensitive compound inference.

%============================================================
% Motivation 2: multi-property design and the shared-structure idea
%============================================================

In practice, however, candidate compounds must simultaneously satisfy multiple physicochemical and pharmacological requirements~\cite{angelo2023multi}, whereas the mol-infer framework and most other QSPR and inverse QSPR methods are designed to handle a single target property at a time. The straightforward extension to multiple properties is to treat each one independently, selecting property-specific descriptors and training a separate predictive model for each property. This independent-model strategy, however, overlooks a basic fact: the multiple properties of a compound are all determined by the \emph{same} molecular structure, and are therefore expected to be governed, at least in part, by common structural characteristics. As a result, a single subset of molecular descriptors may be informative for several properties at once, yielding a compact, common representation on which all target properties can be predicted and inferred simultaneously. This is especially useful for inverse design, where a single shared descriptor set defines one smaller search space that targets all properties at once, instead of reconciling separate descriptor sets chosen per property.

A few recent studies have addressed multiple properties simultaneously, though they remain limited in scope. Guo et al.~\cite{guo2024diffusing}, Yang et al.~\cite{yang2025diffmc}, and Yang et al.~\cite{yang2024enabling}, for instance, proposed diffusion-based, multi-conditional, and Pareto-based frameworks for multi-objective molecular generation. Owing to their probabilistic generative or heuristic optimization nature, however, these methods do not guarantee the optimality and exactness of the generated compounds under the trained model. Consequently, to our knowledge, no existing framework simultaneously (i)~infers compounds satisfying {multiple} target-property constraints and (ii)~provides mathematical guarantees of optimality and exactness under the learned model.

To fill this research gap, we propose an ANN-MILP-based framework for simultaneous multi-property inverse molecular design. The framework represents multiple molecular properties through a compact set of shared graph-theoretic descriptors, predicts them jointly using a single multi-output ANN, and embeds the trained predictor into an MILP formulation for the simultaneous inference of chemical graphs that guarantees of optimality and exactness under the learned model. Since different target properties may depend on different aspects of molecular structure, a key challenge is to construct a shared descriptor set that remains both compact and sufficiently informative across all targets. To address this, we develop a two-stage descriptor selection strategy combining LASSO regression and a weighted forward stepwise procedure (FSP).
Using these descriptors, we train one multi-output ANN to predict all target properties jointly, and extend the $\text{MILP}_{\mathrm{ANN}}$ formulation of the mol-infer framework to embed this network, so that a single optimization model infers a chemical graph satisfying all target-property constraints at once. The extended formulation preserves the chemical graph reconstruction mechanism of mol-infer while handling all properties within one model. As a by-product, this design avoids building a separate predictive model and a separate $\text{MILP}_{\mathrm{ANN}}$ encoding for each property, handling them within a single model and MILP formulation and thereby simplifying the overall formulation. 
We evaluate the proposed model on 10,000 molecules randomly selected from the benchmark QM9 dataset~\cite{ramakrishnan2014quantum} using 157 diverse property combinations of size up to 15 drawn from 17 properties. The results show that multiple properties can be predicted simultaneously with accuracy comparable to single-target ANN models~\cite{batool2025unified}, and that the framework infers molecular structures satisfying up to fifteen target-property and structural constraints under the learned models. 
All source codes, datasets and experimental results are publicly available at \url{https://github.com/ku-dml/mol-infer/tree/master/Multi-property_ANN_MILP}.

The remainder of this paper is organized as follows. Section~\ref{sec:extended_framework} describes the proposed multi-target framework. Section~\ref{ER} presents the experimental results and discussion. Finally, Section~\ref{CR} concludes the paper.

\section{Proposed model}
\label{sec:extended_framework}

\begin{figure}[ht]
    \centering
    \includegraphics[width=0.95\columnwidth]{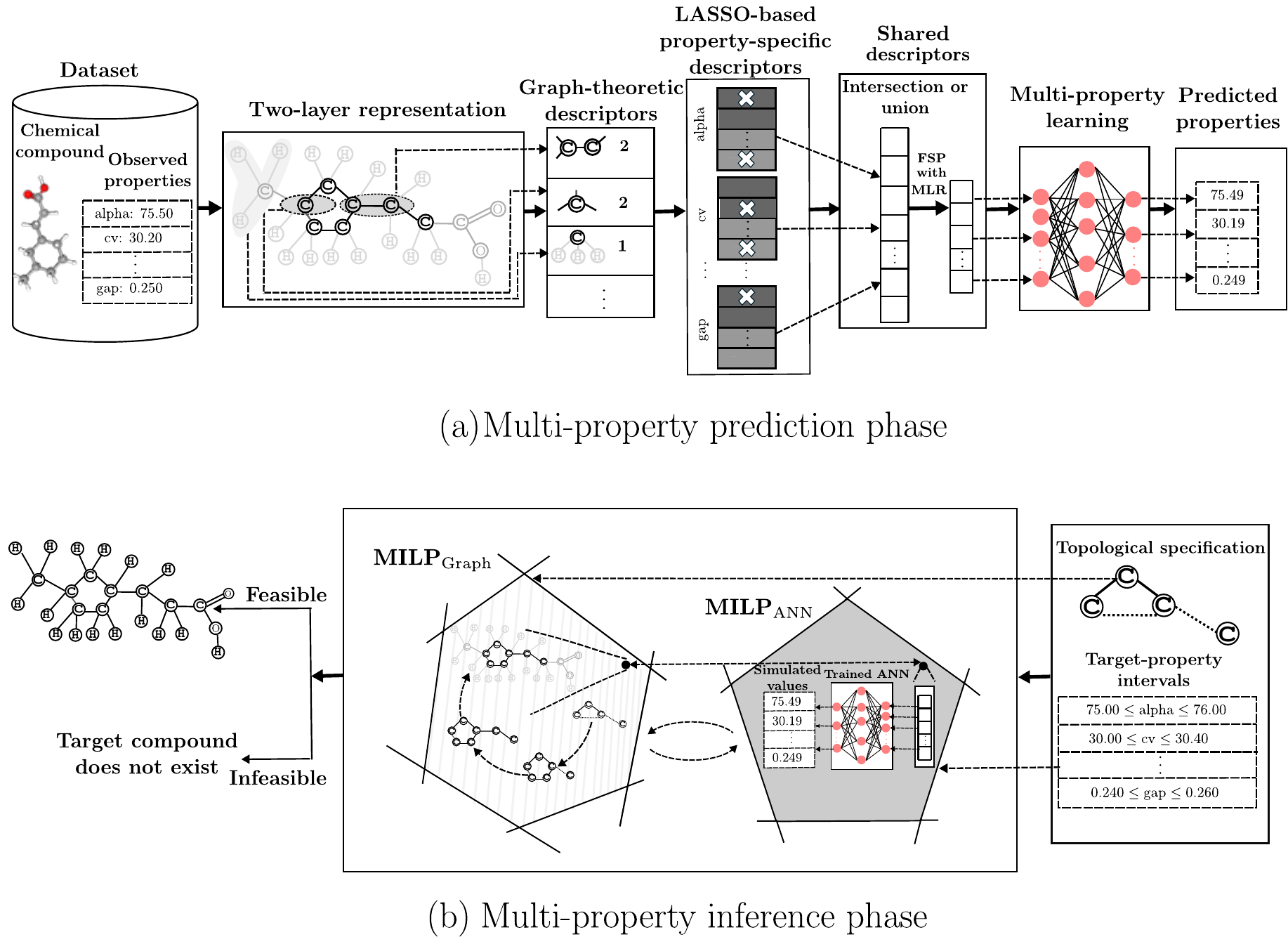}
    \caption{ {An illustration of the proposed framework: (a) multi-property prediction phase; (b) multi-property inference phase.}}
    \label{fig:proposed_model}
\end{figure}

The proposed model builds upon the mol-infer framework by integrating simultaneous multi-property prediction with inverse molecular design. The framework consists of two main phases. In the prediction phase, a single multi-output ANN is trained to predict multiple molecular properties from graph-theoretic descriptors. In the inference phase, the trained ANN is embedded into an MILP formulation to infer chemical graphs that satisfy multiple target-property constraints while preserving prescribed structural constraints under the learned model. An illustration of the proposed framework is shown in Fig.~\ref{fig:proposed_model}. The two phases are described in detail below.

%%%%%%%%%%%%%%%%%%%%%%%%%%%%%%%%%%%%%%%%%%%

\subsection{Multi-property prediction phase}
\label{sec:phase1}

This phase consists of four 
sequential stages: compound modeling, graph-theoretic descriptor 
construction, shared descriptor selection, and multi-target 
ANN training as illustrated in Fig.~\ref{fig:proposed_model}(a). The details of these stages are given below.
%%%%%%%%%%%%%%%%%

\begin{figure}[ht]
\centering
\includegraphics[width=0.95\columnwidth]{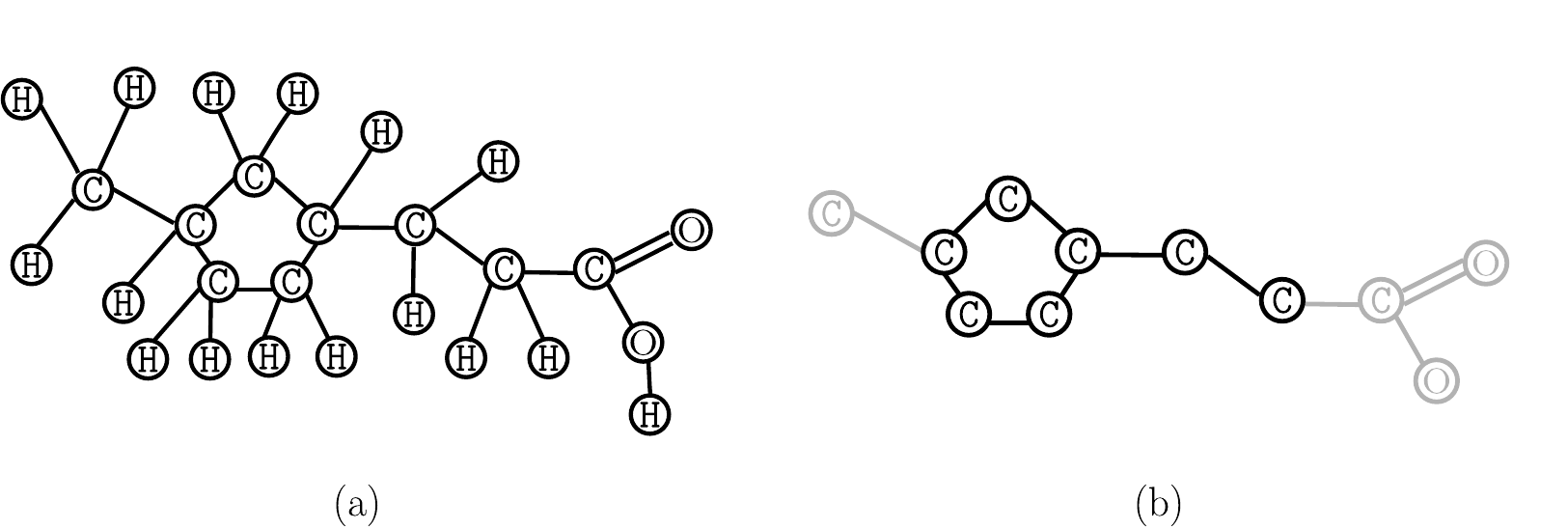}
\caption{(a) Chemical graph representation of \texttt{3-(3-Methylcyclopentyl)propanoic acid}; (b) hydrogen-suppressed chemical graph of the graph in (a), where the interior and exterior parts are illustrated in black and gray, respectively.}
\label{fig:full_graph}
\end{figure}

\paragraph{{\bf Compound modeling} }
An appropriate compound representation is
essential for capturing the structural characteristics that
determine compound properties. We adopt
graph-theoretic representation~\cite{zhu2022method} based on 2D
structural information, such as atom types and bond multiplicities.
Each chemical compound is represented as a \emph{chemical graph}
$\mathbb{C} = (H, \alpha, \beta)$~\cite{zhu2022method}, where $H$ is a
graph (see Fig.~\ref{fig:full_graph}(a) for the compound
\texttt{3-(3-methylcyclopentyl)propanoic acid} as an example.)
\textcolor{black}{We denote by $V(H)$ and $E(H)$ the vertex set and edge set of $H$, respectively. 
Let $\Lambda$ denote the set of chemical elements considered in mol-infer, such as carbon ({\tt C}), hydrogen ({\tt H}), and oxygen ({\tt O}).
The mapping $\alpha : V(H) \rightarrow \Lambda$ assigns
a chemical element to each vertex in $V(H)$, while $\beta : E(H) \rightarrow \{1, 2, 3\}$ specifies the bond
multiplicity of each edge in $E(H)$. }
%\textcolor{black}{Here, $V(H)$ and
%$E(H)$ denote the vertex and edge sets of $H$, which represent atoms and
%chemical bonds, respectively, and $\Lambda$ denotes the set of chemical
%elements.}

To capture in-depth structural information of each chemical compound, we employ
the \emph{two-layer representation} by Shi et al.~\cite{shi2021inverse}, constructed
from the hydrogen-suppressed chemical graph obtained by removing
hydrogen atoms, as illustrated in Fig.~\ref{fig:full_graph}(b).
Based on a parameter $\rho$, the graph is partitioned into an \emph{interior part},
capturing the internal molecular structure, and an \emph{exterior part},
consisting of \emph{fringe trees} to capture the information of terminal functional groups attached to
the interior. Roughly, a vertex $v$ belongs to the interior if its graph-theoretic \emph{height}
is at least $\rho$ and to the exterior otherwise. 

%%%%%%%%%%%%%%%%%%%%%%%%%%%%%%%%%%%%%%%%

\paragraph{{\bf Graph-theoretic descriptors} }
%%%%%%
We employ graph-theoretic descriptors that characterize molecular structure at two levels. \emph{Global} descriptors summarize the molecule as a whole, including the number of non-hydrogen atoms, the graph rank, the average atomic mass, and degree-based \textcolor{black}{number of vertices}. \emph{Local} descriptors characterize finer structural patterns within the interior and exterior parts of the two-layer representation, and comprise the following:
\begin{itemize}
    \item \emph{Basic local descriptors}: the frequencies of vertex degrees and bond multiplicities in the interior part, and the occurrences of chemical elements in each part;
    \item \emph{Edge configurations}: the labeled bonding patterns between adjacent interior atoms;
    \item \emph{Fringe-tree configurations}: the rooted substructures appearing as fringe trees;
    \item \emph{Adjacency configurations}: the bonding patterns at leaf edges.
\end{itemize}
The complete definitions of these descriptors follow Zhu et al.~\cite{zhu2022method}.

\paragraph{{\bf Shared descriptors}} 
%%%%%%%%%%%%%

To obtain a compact shared descriptor set for multi-property prediction, we perform descriptor selection in two stages. In the first stage, LASSO regression~\cite{tibshirani1996regression} is applied independently to each target property to identify informative descriptors while promoting sparsity through regularization. Let $\mathcal{C}$ \textcolor{black}{denote} the dataset of chemical graphs and $D$ the set of candidate descriptors, where each graph $\mathbb{C}_i\in\mathcal{C}$ has an observed property value $y_i$ and a descriptor vector $\mathbf{x}_i\in\mathbb{R}^{|D|}$. With prediction function $\eta_{\mathbf{w},b}(\mathbf{x})=\mathbf{w}^{\top}\mathbf{x}+b$, regression coefficients $\mathbf{w}$, intercept $b$, and regularization parameter $\lambda$, the LASSO objective is
\begin{equation}
\frac{1}{2|\mathcal{C}|}
\sum_{\mathbb{C}_i \in \mathcal{C}}
\left(y_i-\eta_{\mathbf{w},b}(\mathbf{x}_i)\right)^2
+
\lambda
\sum_{j=1}^{|D|}|w_j|
.
\label{eq:LASSO}
\end{equation}

For each target property $\pi_i$, we train LASSO models over a set of candidate values of $\lambda$ using $k$-fold cross-validation, and select $\lambda_i$ as the value achieving the highest median testing coefficient of determination,
\begin{equation}
\mathrm{R}^2_{\pi_i}
=
1-
\frac{
\sum_{k=1}^{|\mathcal{C}|}
\left(y_{k,\pi_i}-\hat{y}_{k,\pi_i}\right)^2
}{
\sum_{k=1}^{|\mathcal{C}|}
\left(y_{k,\pi_i}-\bar{y}_{\pi_i}\right)^2
},
\label{eq:r2_score}
\end{equation}
where $y_{k,\pi_i}$ and $\hat{y}_{k,\pi_i}$ are the \textcolor{black}{observed} and predicted values of $\pi_i$ for compound $\mathbb{C}_k$, \textcolor{black}{and} $\bar{y}_{\pi_i}$ is \textcolor{black}{the} mean
\textcolor{black}{of $y_{k,\pi_i}$}. From the resulting model, a descriptor $d_j$ is retained if the magnitude of its LASSO coefficient satisfies $|w_j|\geq\epsilon$, where $\epsilon$ is a threshold that discards numerically insignificant coefficients.

\comblu{The descriptor subsets selected for the $m$ target properties are then combined through a union or intersection strategy to form an initial candidate set. 
The union includes descriptors selected by LASSO for at least one target property, whereas the intersection includes only those selected for every target property. The resulting set 
may still contain redundant descriptors, and is therefore refined by a weighted forward stepwise selection (FSP).}
Starting from an empty set, we test each remaining descriptor in turn by tentatively adding it to the
current set of the selected descriptors. For each resulting set, we fit a separate multiple linear
regression model for each target property by setting $\lambda=0$
in~\eqref{eq:LASSO} and evaluate each model using $k$-fold
cross-validation. 
For each fold, weighted sum 
$\sum_{i=1}^{m}p_i \mathrm{R}_{\pi_i}^{2}$ of the testing coefficients of determination $\mathrm{R}_{\pi_i}^{2}$ is computed, where $p_i$ is the weight
assigned to property $\pi_i$. 
The descriptor with the highest median weighted
score over $k$ folds is added to the current set. This process continues until the
desired number of descriptors is reached. The resulting
\emph{shared descriptor set} serves as the input to the multi-output ANN.

%%%%%%%%%%%%%%%%%%%%%%%%%%%%%%%%%%%%%%%%%%%%%%%%%%%
\paragraph{{\bf Multi-property learning}}
%XXX use multi-property instead of  multi-property every whereXXXXXX\\
%%%%%%%%%%%%%
We predict all target properties with a single multi-output ANN. Because the properties are associated with the same compounds and described by the same shared descriptors, a common input representation is shared across all prediction tasks, while the output layer produces one value per property. All hidden layers are likewise shared, so that the network can learn structural features relevant to several properties at once. Consequently, a single network is trained and embedded within one MILP formulation, rather than a separate model and MILP for each property.

Formally, for $d$ shared descriptors and $m$ target properties, the network has $d$ input neurons and $m$ output neurons, one per property, and is fully connected, so that every hidden neuron contributes to the prediction of every property. 
\comblu{The network is trained jointly across all target properties
by minimizing the mean squared error (MSE), averaged over the samples
and output neurons in each training batch:
\begin{equation}
\mathcal{L}_{\mathrm{MSE}}
=
\frac{1}{nm}
\sum_{k=1}^{n}\sum_{i=1}^{m}
\left(y_{k,\pi_i}-\hat{y}_{k,\pi_i}\right)^2,
\label{eq:ann_mse}
\end{equation}
where $n$ is the number of samples in the training batch.}
The architecture is determined by hyperparameter optimization over a predefined search space, varying the number of hidden layers and the number of ReLU-activated neurons per layer. 
Each candidate architecture is evaluated using one round of $k$-fold
cross-validation, and the median testing coefficient of determination $\mathrm{R}^2_{\pi_i}$ of each property is computed. 
Within each fold, training stops when the training
coefficient of determination reaches or exceeds $\mu^{\mathrm{stp}}$
for every target property or when the number of training iterations
reaches $\tau_{\max}$.  
The architecture with the highest
weighted score $\sum_{i=1}^{m}p_i \mathrm{R}_{\pi_i}^{2}$ is selected.
%where $p_i$ is the weight assigned to property $\pi_i$. 
The selected
architecture is then evaluated using $r$ repetitions of $k$-fold
cross-validation.

%%%%%%%%%%%%%%%%%%%%%%%%%%%%%%%%%%%%%%%%%%%%%%%%%%%%%%%%%%%%%%%%%%%%%%%%%%%%%%%%%%%%%%%%%%%%%%%%%%%%%%%%%%%%%%%%%%%%%%%%%%%%%%%%%%%%%%%%%%%%%%%%%%%%%%%%%%%
\subsection{Multi-property inference phase}
\label{sec:Phase2}

In this phase, we infer chemical graphs satisfying prescribed multi-property constraints using the trained multi-output ANN from the prediction phase. The formulation builds upon the mol-infer framework~\cite{zhu2022method}, which \textcolor{black}{formulates} inverse molecular design as an MILP problem. Fig.~\ref{fig:proposed_model}(b) illustrates the inference phase.

\begin{figure}[htbp]
\centering
\includegraphics[width=0.9\textwidth]{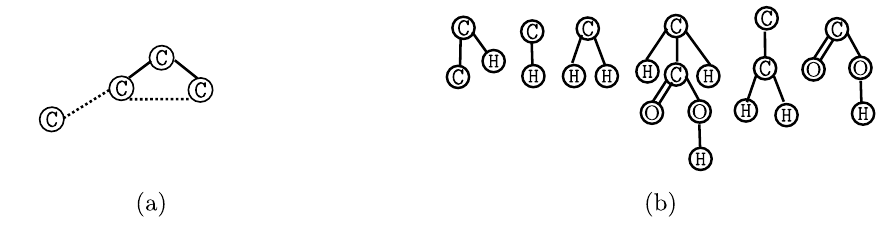}
\caption{(a) A seed graph $G_\mathbb{C}$ of the chemical graph shown in Fig.~\ref{fig:full_graph} where dotted edges must be replaced by paths of length at least $2$ in the inferred chemical graph; (b) a set of admissible fringe trees.}
\label{fig:topological_specification}
\end{figure}

Given lower and upper target-property vectors
$\underline{\mathbf{y}}^{*} = (\underline{y}^{*}_{1}, \dots, \underline{y}^{*}_{m})$
and
$\overline{\mathbf{y}}^{*} = (\overline{y}^{*}_{1}, \dots, \overline{y}^{*}_{m})$
together with a \emph{topological specification} $\sigma$,
the goal is to infer a chemical graph $\mathbb{C}$ whose predicted value $\pi'_i(\mathbb{C})$ for each property $\pi_i$ lies within the prescribed interval $[\underline{y}^{*}_{i},\, \overline{y}^{*}_{i}]$ and satisfies the topological specifications.
The topological specification $\sigma$ describes the admissible chemical graph space and allows domain-specific constraints to be incorporated into the inference process. \textcolor{black}{The topological} specification consists of:
\begin{itemize}
    \item a seed graph $G_\mathbb{C}$, representing the abstract structure of the target compound;
    \item a set of rooted \textcolor{black}{chemical} trees defining the admissible fringe trees;
    \item lower and upper bounds on structural quantities such as atom frequencies, bond multiplicities, and \textcolor{black}{number of vertices}.
\end{itemize}
An example of a seed graph and a set of admissible fringe trees with $\rho = 2$ is shown in Figs.~\ref{fig:topological_specification}(a) and (b), respectively; further details on constructing the topological specification are given in~\cite{zhu2022method}.

Following mol-infer, the inverse-QSPR problem is formulated by integrating two MILP components, $\mathrm{MILP}_{\mathrm{ANN}}$ and $\mathrm{MILP}_{\mathrm{Graph}}$. The component $\mathrm{MILP}_{\mathrm{ANN}}$ encodes the weights and biases of the trained ANN and simulates its computation within the MILP, while $\mathrm{MILP}_{\mathrm{Graph}}$ reconstructs chemical graphs satisfying the topological specification $\sigma$ whose descriptors are
consistent with those inferred by $\mathrm{MILP}_{\mathrm{ANN}}$.  The latter component is unchanged from mol-infer, since we use the same descriptors and topological specification; the extension lies in $\mathrm{MILP}_{\mathrm{ANN}}$, which now simulates a multi-output ANN and thereby incorporates multiple target-property constraints in place of the single-output formulation of~\cite{akutsu2019mixed}.

Solving the two components simultaneously yields a feature vector and a chemical graph whose predicted property values satisfy all prescribed target-property intervals. If the MILP is feasible, the inferred graph satisfies both the structural constraints encoded in $\sigma$ and all target-property requirements; if it is infeasible, no chemical graph satisfying these constraints exists within the search space defined by $\sigma$ and the prescribed intervals under the learned model.

%%%%%%%%%%%%%%%%%%%%%%%%%%%%%%%%%%%%%%%%%%%%%%%%%%%%
\section{Experimental results and discussion}
\label{ER}
This section evaluates the proposed framework in terms of descriptor construction, predictive performance, and inverse-design capability. 
\textcolor{black}{In Section~\ref{subsec:sds}}, we examine whether compact descriptor sets shared across multiple target properties can be identified from the original graph-theoretic descriptors. \textcolor{black}{In Sections~\ref{sec:ANN},~\ref{sub:perform} and~\ref{subsec:comp}, we} evaluate whether these shared descriptors support accurate simultaneous prediction of multiple properties using a single multi-output ANN. \textcolor{black}{In Section~\ref{sec:ER phase2},} we validate that the trained predictor can be embedded into the ANN-MILP framework to infer chemical graphs satisfying multiple prescribed target-property constraints. 
The experiments were conducted on 10,000 compounds randomly selected from the benchmark QM9 dataset~\cite{ramakrishnan2014quantum}, using 80\% of the data for training and the remaining 20\% for testing in each cross-validation run. Although QM9 provides 19 target properties  listed in Table~\ref{tab:property_notation}, we consider 17 of them in this study.  {The remaining two properties, rotational constant \texttt{A}~($\pi_{18}$) and dipole moment \texttt{mu} ($\pi_{19}$), were excluded because ANN-based prediction did not achieve satisfactory performance for them even in the single-property setting. Therefore they were not included in the subsequent multi-property inverse-design experiments.}
The experiments were carried out on a machine with an Intel Core i7-9700 CPU (3.0 GHz, up to 4.7 GHz) and 16 GB DDR4 RAM.
%running Ubuntu 20.04.6 LTS (64-bit), equipped with an Intel Core i7-9700 processor (3.00~GHz, 8 cores) and approximately 16~GB of RAM.

\begin{table*}[ht]
\centering
\caption{QM9 properties with their corresponding units and notations.}
\label{tab:property_notation}
\small
\renewcommand{\arraystretch}{1.5}
\setlength{\tabcolsep}{1.5pt}

\resizebox{\textwidth}{!}{%
\begin{tabular}{c*{19}{c}}
\hline
\textbf{Properties}
& \texttt{alpha}
& \texttt{r2}
& \texttt{zpve}
& \texttt{cv}
& \texttt{gap}
& \texttt{lumo}
& \texttt{homo}
& \texttt{u0}
& \texttt{u298}
& \texttt{h298}
& \texttt{g298}
& \texttt{u0\_atom}
& \texttt{u298\_atom}
& \texttt{h298\_atom}
& \texttt{g298\_atom}
& \texttt{B}
& \texttt{C}
& \texttt{A}
& \texttt{mu} \\

\hline
\textbf{Units}
& $\mathrm{Bohr}^3$
& $\mathrm{Bohr}^2$
& Hartree
& $\mathrm{cal\,mol^{-1}\,K^{-1}}$
& Hartree
& Hartree
& Hartree
& Hartree
& Hartree
& Hartree
& Hartree
& $\mathrm{kcal\,mol^{-1}}$
& $\mathrm{kcal\,mol^{-1}}$
& $\mathrm{kcal\,mol^{-1}}$
& $\mathrm{kcal\,mol^{-1}}$
& GHz
& GHz
& GHz
& Debye \\

\hline
\textbf{Notations}
& $\pi_1$ & $\pi_2$ & $\pi_3$ & $\pi_4$ & $\pi_5$
& $\pi_6$ & $\pi_7$ & $\pi_8$ & $\pi_9$ & $\pi_{10}$
& $\pi_{11}$ & $\pi_{12}$ & $\pi_{13}$ & $\pi_{14}$
& $\pi_{15}$ & $\pi_{16}$ & $\pi_{17}$
& $\pi_{18}$ & $\pi_{19}$ \\

\hline
\end{tabular}%
}
\end{table*}
\FloatBarrier

\subsection{Prediction phase results}
\label{sec:ER phase1}

%This subsection examines the descriptor-selection and prediction stages of the proposed framework across diverse property combinations.  
\textcolor{black}{Preliminary experiments showed that some pairs involving the
properties \texttt{B}~($\pi_{16}$) or \texttt{C}~($\pi_{17}$)
yielded relatively low predictive performance, as discussed in
Section~\ref{sub:perform}.
We therefore did not consider higher-order combinations containing these low-performing pairs, and restricted
the study to combinations of size up to 15 properties, in order to focus the
analysis on settings for which meaningful multi-property prediction and
inference can be assessed.} Accordingly, we consider all possible distinct property pairs (136 in total) over all 17 properties, together with five representative triplet combinations, five representative quadruplet combinations, and one representative combination for each higher order from 5 to 15 target properties. These 157 combinations are given in Figs.~\ref{fig:pairwise_descriptor_int} and
\ref{fig:all_descriptors}.
 
%%%%%%%%%%%%%%%%%%%%%%%%%%%%%%%%%%%%%%%%%%%%%%%%%%
\subsubsection{Shared descriptor selection}
\label{subsec:sds}
For each combination, property-specific descriptor subsets are selected through LASSO-based screening and then combined using either the intersection or union strategy. 
To refine these LASSO-based subsets, the weighted FSP was used to generate candidate shared descriptor sets of sizes ranging from 15 to 50. For each candidate size, ANN models with different architectures were evaluated using the coefficient of determination, and the descriptor set and architecture with the highest predictive coefficient of determination score were selected.
% followed by weighted FSP. 
For descriptor selection, the regularization parameter of the LASSO model was chosen from
$\lambda \in \{0, 10^{-6}, 10^{-5}, 10^{-4}, 10^{-3}, 0.01, 0.05, 0.1\}$,
the coefficient threshold was set to $\epsilon=10^{-6}$. 
%\textcolor{black}{The selected values of $\lambda$ are provided in Supplementary File S1.} 
In the FSP stage, all target properties were treated with equal importance by setting $p_i = 1/m$ for $i = 1, \ldots, m$, where $m$ denotes the number of target properties.
We used 5-fold cross-validation repeated five times for LASSO regression and once for multiple linear regression to compute the coefficient of determination.
All computational experiments were implemented in Python 3.8.20. LASSO regression, multiple linear regression, forward stepwise selection, and cross-validation were carried out using scikit-learn 1.3.2, with NumPy 1.24.3 and pandas 1.5.3 used for numerical computation and data handling. 

\begin{figure}[!ht]
\centering
\includegraphics[width=0.99\columnwidth]{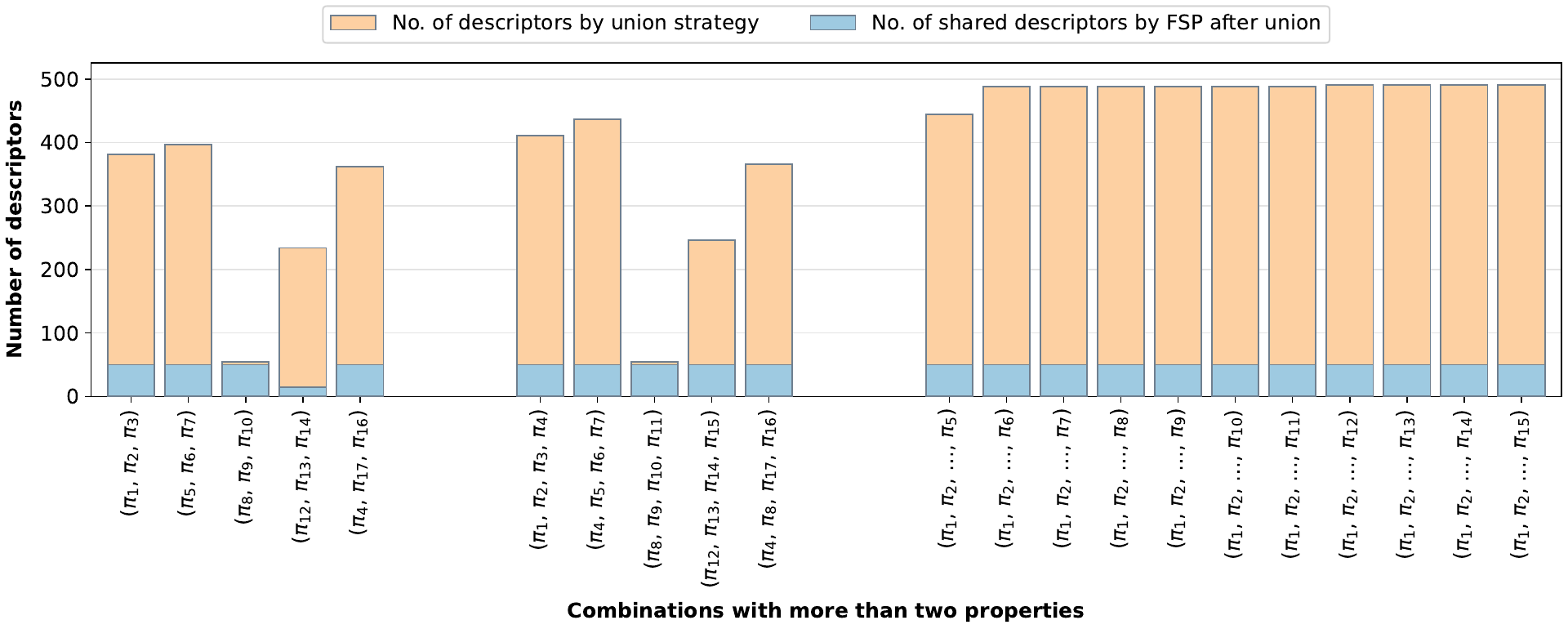}
\caption{Sizes of the descriptor sets for higher-order property combinations under the union strategy after LASSO, and the corresponding sizes of the shared descriptor sets after FSP. }
\label{fig:all_descriptors}
\end{figure}

\textcolor{black}{Detailed experimental results of LASSO and FSP are provided in Supplementary File S1 and S2, respectively.}
Figs.~\ref{fig:pairwise_descriptor_int} and
\ref{fig:all_descriptors} summarize the descriptor-selection results for property pairs and higher-order property combinations. Starting from the full set of graph-theoretic descriptors (630 in total), the initial LASSO screening retains descriptor subsets whose sizes vary substantially across property combinations. { For pairwise combinations, the number of descriptors retained after LASSO ranges from 36 to 236   under the intersection strategy and from 54 to 441} under the union strategy  (Fig.~\ref{fig:pairwise_descriptor_int}).
%{As shown in Fig.~\ref{fig:pairwise_descriptor_int}, the intersection strategy consistently yields smaller shared descriptor sets than the union strategy for property pairs. \textcolor{black}{The pairwise prediction results for the two strategies are otherwise broadly comparable, although the union-based descriptor sets avoid the weakest cases observed under the intersection strategy (Section~\ref{sub:perform} and Fig.~\ref{fig:pair_heatmaps}(b)).} 
%We therefore focus on the union strategy for combinations involving three or more target properties.}
Under the union strategy, the number of descriptors retained after LASSO for triplets, quadruplets, and larger combinations ranges from 54 to 491 (Fig.~\ref{fig:all_descriptors}). These variations depend more on the specific choice of target properties than on the number of properties itself, suggesting that some property combinations share more structural information than others already at the initial screening stage. After FSP, the final shared descriptor sets contain 15--50 descriptors, with most higher-order combinations selecting around 50 descriptors (Fig.~\ref{fig:all_descriptors}). This substantial reduction from the larger sets retained after LASSO suggests that considerable redundancy remains after the initial screening, while the structural information relevant to each property combination can still be represented by a comparatively small shared descriptor set. The selected ANN architectures and their prediction performance are discussed in Section~\ref{sec:ANN}.

\begin{figure}[!ht]
\centering
\includegraphics[width=0.99\columnwidth]{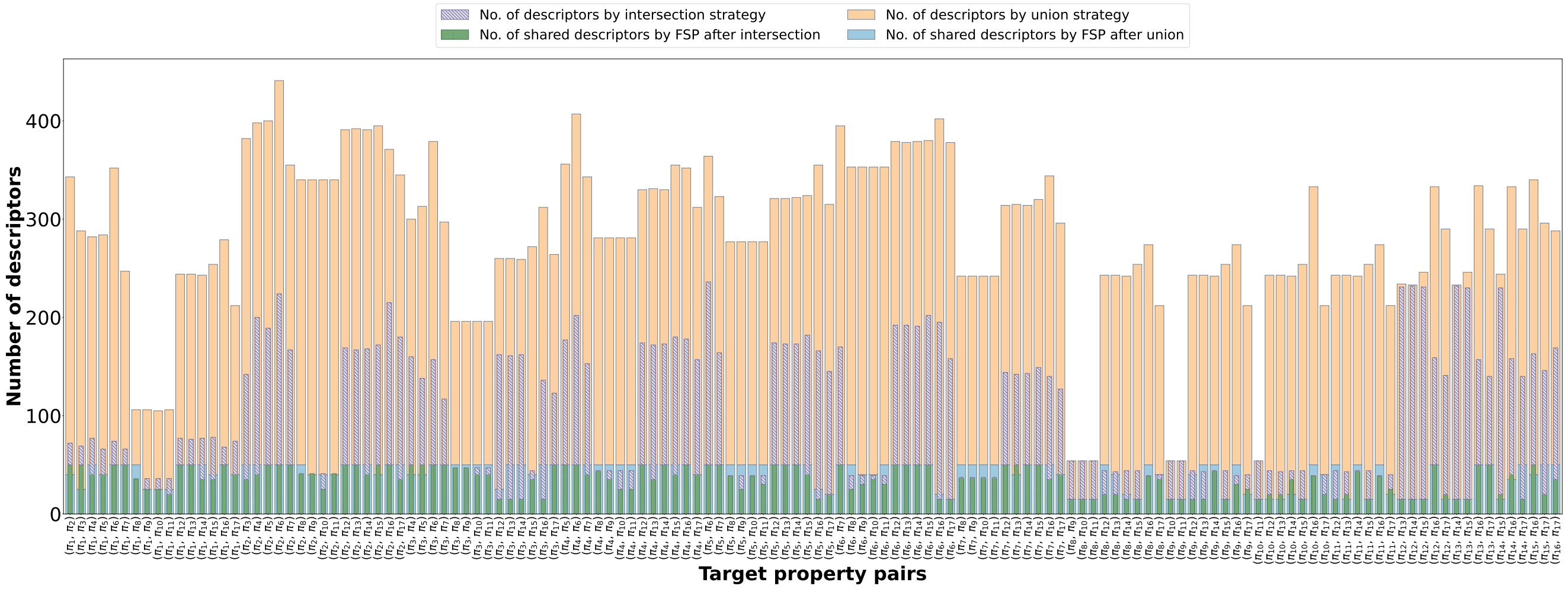}
\caption{Sizes of the descriptor sets for property pairs under the intersection and union strategy after LASSO, and the corresponding sizes of the shared descriptor sets after FSP.}
\label{fig:pairwise_descriptor_int}
\end{figure}

%\begin{figure}[!ht]
%\centering
%\includegraphics[width=0.99\columnwidth]{fig/union_fsp-pairs.pdf}
%\caption{Descriptor-set sizes for property pairs under the union strategy after LASSO, and the corresponding shared descriptor-set sizes after FSP.
%}
%\label{fig:pairwise_descriptor_union}
%\end{figure}
\FloatBarrier

\noindent

\subsubsection{Selected ANN architectures}\label{sec:ANN}
\textcolor{black}{
The multi-output ANN models were implemented using TensorFlow 2.13.1 and Keras 2.13.1 and trained with the Adam optimizer using a learning rate of $0.001$. The coefficient of determination was used for early
stopping and architecture selection, not as the training objective.. Hyperparameter optimization was performed using
Optuna 4.5.0 over 10 trials, considering architectures with up to
eight hidden layers and 16--125 neurons per hidden layer. Each
candidate architecture was evaluated using one round of 5-fold
cross-validation. Within each fold, training stopped when the
training coefficient of determination reached or exceeded
$\mu^{\mathrm{stp}}=0.98$ for every target property or when
the number of training iterations reached $\tau_{\max}=1{,}000$.
We assigned equal weights ($p_i=1/m$) to the $m$ target properties
and selected the architecture with the highest weighted score.
The selected architecture was then evaluated using ten repetitions
of 5-fold cross-validation.
% and therefore the architecture with the heights score $\sum_{i=1}^{m}p_i \mathrm{R}_{\pi_i}^{2}$ $The architecture selected for each property combination was the one attaining the highest~$\mathrm{R}^2_{\mathrm{avg}}$ (Eq.~\ref{eq:r2_avg}),
  %and it was then evaluated by 5-fold cross-validation repeated ten times.
  }

\begin{figure}[!ht]
\centering
\includegraphics[width=1\columnwidth]{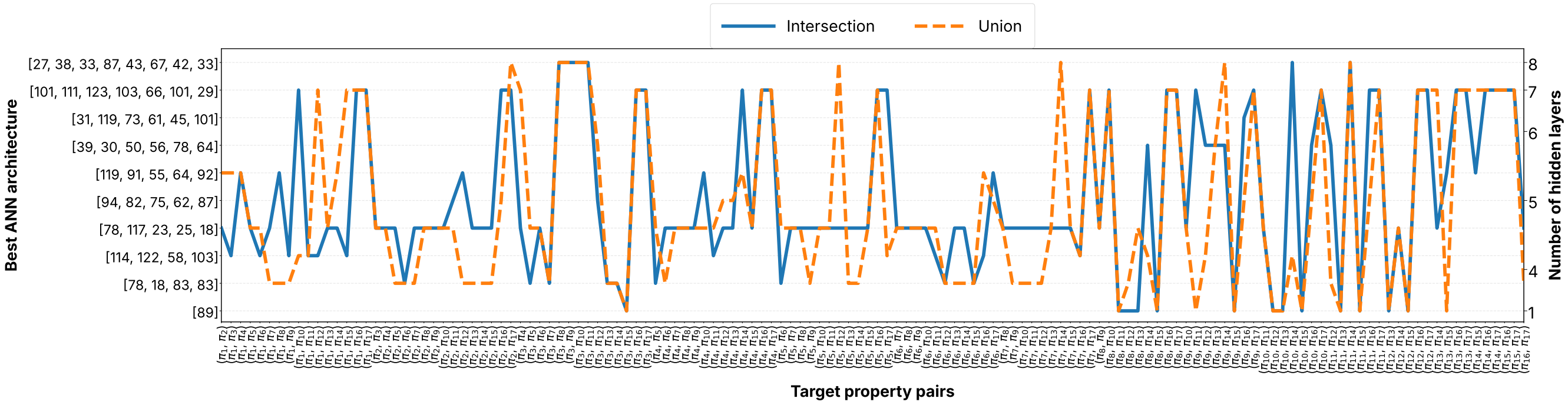}
\caption{Best ANN architectures obtained for the multi-property prediction tasks using the intersection or union strategy. 
%The two lines represent the selected ANN architectures for the intersection and union cases, respectively.
}
\label{fig:best_arch_un_in}
\end{figure}

\begin{figure}[!ht]
\centering
\includegraphics[width=1\columnwidth]{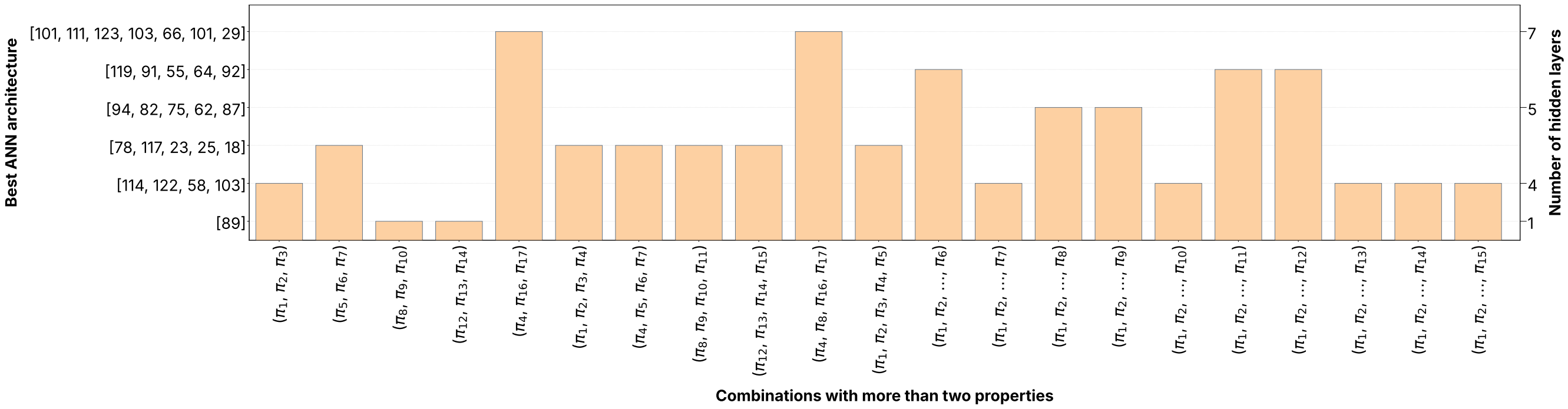}
\caption{Best ANN architectures for triplets, quadruplets, and higher-order combinations of up to 15 target properties using the union strategy.}
\label{fig:best_arch}
\end{figure}

Figs.~\ref{fig:best_arch_un_in} and~\ref{fig:best_arch} summarize the ANN architectures selected for the multi-property prediction tasks. For pairwise combinations, Fig.~\ref{fig:best_arch_un_in} shows that the selected architectures depend on both the property pair and the descriptor-sharing strategy. 
%\textcolor{black}{Specifically, among the 136 property
%pairs, the union strategy selected fewer xXXup to XXXX hidden layers in 32 pairs, the intersection
%strategy selected fewer hidden layers in 20 pairs, and both strategies selected the
%same number of hidden layers in 84 pairs. XXX if the corresponding are not good then simply remove them
%A plausible explanation is that the union strategy
%preserves a broader description of the two target properties by retaining descriptors selected for
%either property, thereby allowing the predictive task to be captured with a simpler network.} 
%For higher-order combinations, only the union strategy is considered, since it performed slightly better in the pairwise experiments.
The architectures corresponding to the higher-order combinations are shown in Fig.~\ref{fig:best_arch}. For triplets and quadruplets, the selected networks range from shallow to moderately deep architectures, while for combinations involving 5 to 15 target properties, the selected architectures are concentrated around four or five hidden layers. This suggests that the complexity of the selected ANN architecture is influenced more by the descriptor representation and the specific property combination than by the number of target properties alone.

%%%%%%%%%%%%%%%%%%%%%%%%%%%%%%%%%%%%%%%%%%%%%%%%%%%%%%%%%%%%%%%%%%%%%%%%%%%%%%%%%%%%%%%%%%%%%%%%%%%%%%%%%%
\FloatBarrier

%%%%%%%%%%%%%%%%%%%%%%%%%%%%%%%%%%%%%%%%%%%%%%%%%%
\FloatBarrier

%%%%%%%%%%%%%%%%%%%%%%%%%%%%%%%%%%%%%%%%%%%%%%%%%%%%%%%%%%%%%%%%%%%%%%%%%%%%%%%%%%%%%%%%%%%%%%%%%%%

%%%%%%%%%%%%%%%%%%%%%%%%%%%%%%%
\subsubsection{Performance of the selected ANN}\label{sub:perform}
The selected architecture for each property combination was evaluated over ten repetitions of 5-fold cross-validation. 
For each fold, we computed $\mathrm{R}^2_{\mathrm{avg}}$ as the mean
of the property-wise coefficients of determination and reported its
median across all folds. We ranked the folds by
$\mathrm{R}^2_{\mathrm{avg}}$ and averaged the additional metrics
over the two middle folds. These metrics included the property-wise
coefficient of determination $\mathrm{R}^2_{\pi_i}$, mean absolute
error $\mathrm{MAE}_{\pi_i}$, and normalized mean absolute error
$\mathrm{NMAE}_{\pi_i}$, as well as the corresponding errors
averaged across properties $\mathrm{MAE}_{\mathrm{avg}}$ and
$\mathrm{NMAE}_{\mathrm{avg}}$.

\textcolor{black}{Detailed prediction results including the training and testing scores are provided in Supplementary Files S2 and S3.}
Figs.~\ref{fig:pair_heatmaps}--\ref{fig:higher_order_NMAE_bar_graph} summarize the prediction results for property pairs, triplets, quadruplets, and higher-order combinations containing 5 to 15 target properties. \textcolor{black}{For property pairs, Fig.~\ref{fig:pair_heatmaps}(a) (resp., Fig.~\ref{fig:NMAE_plot}(a)) shows the testing $\mathrm{R}^2_{\mathrm{avg}}$ (resp., $\mathrm{NMAE}_{\mathrm{avg}}$) scores under the intersection and union strategies, while Fig.~\ref{fig:pair_heatmaps}(b) 
(resp., Fig.~\ref{fig:NMAE_plot}(b)) shows the individual testing $\mathrm{R}^2_{\pi_i}$ (resp., $\mathrm{NMAE}_{\pi_i}$) scores.
The corresponding training scores are  provided in Supplementary Files S2 and S3.}
%Similarly, Fig.~\ref{fig:NMAE_plot}(a) shows the testing $\mathrm{NMAE}_{\mathrm{avg}}$ scores under the intersection and union strategies, while Fig.~\ref{fig:NMAE_plot}(b) shows the individual testing $\mathrm{NMAE}_{\pi_i}$ scores of each pair. The training and testing $\mathrm{R}^2$ scores for property pairs under both strategies, as well as those for higher-order combinations, are provided in Supplementary File~S2, and the corresponding MAE and NMAE results, including the training scores, are provided in Supplementary File~S3.} 
For triplets and quadruplets, the training and testing coefficient of determination scores and NMAE results are shown in Figs.~\ref{fig:triplets_plot} and~\ref{fig:triplets_plot2}, respectively. The results for higher-order combinations containing 5 to 15 target properties are presented in Figs.~\ref{fig:five_property_bar_graph} and~\ref{fig:higher_order_NMAE_bar_graph}.
 
For property pairs under the intersection strategy, the training and testing $\mathrm{R}^2_{\mathrm{avg}}$ values range from \textcolor{black}{0.7617} to \textcolor{black}{0.9889} \textcolor{black}{(Supplementary File~S2)} and from \textcolor{black}{0.6633} to \textcolor{black}{0.9839} \textcolor{black}{(Fig.~\ref{fig:pair_heatmaps}(a))}, respectively. Under the union strategy, the corresponding training and testing $\mathrm{R}^2_{\mathrm{avg}}$ values range from \textcolor{black}{0.7729} to \textcolor{black}{0.9888} \textcolor{black}{(Supplementary File~S2)} and from \textcolor{black}{0.6794} to \textcolor{black}{0.9839} \textcolor{black}{(Fig.~\ref{fig:pair_heatmaps}(a))}, respectively. \textcolor{black}{Across the 136 property pairs, the union strategy achieved a higher testing $\mathrm{R}^2_{\mathrm{avg}}$ than the intersection strategy in} \textcolor{black}{94} \textcolor{black}{pairs, a lower testing $\mathrm{R}^2_{\mathrm{avg}}$ in} \textcolor{black}{30} \textcolor{black}{pairs, and the same value in} \textcolor{black}{12} \textcolor{black}{pairs.}

For triplets, the testing $\mathrm{R}^2_{\mathrm{avg}}$ values range from \textcolor{black}{0.8251} to \textcolor{black}{0.9806}, and for quadruplets from \textcolor{black}{0.8610} to \textcolor{black}{0.9805} (Fig.~\ref{fig:triplets_plot}). For higher-order combinations containing 5 to 15 target properties, the testing $\mathrm{R}^2_{\mathrm{avg}}$ values range from \textcolor{black}{0.8939} to \textcolor{black}{0.9462} (Fig.~\ref{fig:five_property_bar_graph}). These results show that strong predictive performance is maintained not only for pairs, but also for triplets, quadruplets, and larger property combinations.
Moreover, among the representative combinations examined here, predictive performance does not show a monotonic decline as the number of target properties increases,  suggesting that prediction quality depends more on how well the selected properties can
be represented jointly than on the number of targets alone.

A more detailed view is obtained from the individual property-wise testing $\mathrm{R}^2_{\pi_i}$ scores shown in Figs.~\ref{fig:pair_heatmaps}(b),\ref{fig:triplets_plot}, and~\ref{fig:five_property_bar_graph}. {Across all prediction tasks, the individual testing $\mathrm{R}^2_{\pi_i}$ values range from \textcolor{black}{\textcolor{black}{0.6012}} to 0.9968 (Fig.~\ref{fig:pair_heatmaps}(b)).
For property pairs under the intersection strategy, \textcolor{black}{64.7\%} of the individual testing $\mathrm{R}^2_{\pi_i}$ values fall in the interval $[0.9,1)$, while the corresponding proportion under the union strategy is 64.7\%.
\textcolor{black}{Under the intersection (resp., union) strategy, \textcolor{black}{12} (resp., four) property pairs have at least one individual testing $\mathrm{R}^2_{\pi_i}$ value below 0.7, with the corresponding values ranging from \textcolor{black}{0.6259} to \textcolor{black}{0.6997} (resp., \textcolor{black}{0.6012} to \textcolor{black}{0.6748}); these cases mostly involve the properties $\pi_{16}$ and $\pi_{17}$ (Fig.~\ref{fig:pair_heatmaps}(b)).}
For triplets, quadruplets, and higher-order combinations with 5 to 15 target properties, all combinations achieved \textcolor{black}{reasonable score} (above 0.7). Moreover, the proportions of individual testing $\mathrm{R}^2_{\pi_i}$ values falling in $[0.9,1)$ were 60.0\%, 70.0\%, and 62.7\%, respectively.
Thus, most individual target properties are predicted with high accuracy even when they are learned jointly with other properties.

{The error-based results in Figs.~\ref{fig:NMAE_plot}, \ref{fig:triplets_plot2}, and~\ref{fig:higher_order_NMAE_bar_graph} provide a complementary assessment. For property pairs, the testing $\mathrm{NMAE}_{\mathrm{avg}}$ values range from \textcolor{black}{0.0032} to \textcolor{black}{0.0414} across the intersection and union strategies \textcolor{black}{(Fig.~\ref{fig:NMAE_plot}(a))}, while the individual testing $\mathrm{NMAE}_{\pi_i}$ values range from \textcolor{black}{0.0027} to \textcolor{black}{0.0571} \textcolor{black}{(Fig.~\ref{fig:NMAE_plot}(b))}. For triplets and quadruplets, the testing $\mathrm{NMAE}_{\mathrm{avg}}$ values range from \textcolor{black}{0.0070} to \textcolor{black}{0.0385} and from \textcolor{black}{0.0066} to \textcolor{black}{0.0323}, respectively (Fig.~\ref{fig:triplets_plot2}). For higher-order combinations containing 5 to 15 target properties, the testing $\mathrm{NMAE}_{\mathrm{avg}}$ values range from \textcolor{black}{0.0148} to \textcolor{black}{0.0245} (Fig.~\ref{fig:higher_order_NMAE_bar_graph}), whereas the $\mathrm{NMAE}_{\pi_i}$ values are in the range \textcolor{black}{0.0043} to \textcolor{black}{0.0466}. \textcolor{black}{Additionally, the mean absolute error (MAE) values are provided in {Supplementary File~S3}.} These error levels are consistent with the coefficient of determination scores and indicate stable predictive performance across a wide range of property combinations.}

These results confirm that the selected multi-output ANN models maintain strong predictive performance under both coefficient-based and error-based evaluation. This suggests that compact shared descriptor sets remain sufficiently informative for simultaneous prediction across diverse molecular-property combinations, from pairs to combinations involving up to 15 target properties.
%%%%%%%%%%%%%%%%%%%%%%%%%%%%%%%%%%%%%%%%%%%%%%%%%%%%%%%%%%%%%%%%%%%%%%%%%%%%%%%%%%%%%%%%%%%%%%%%%%%

\begin{figure}[!ht]
    \centering
    \begin{subfigure}[t]{0.8\textwidth}
        \centering
        \includegraphics[width=\linewidth]{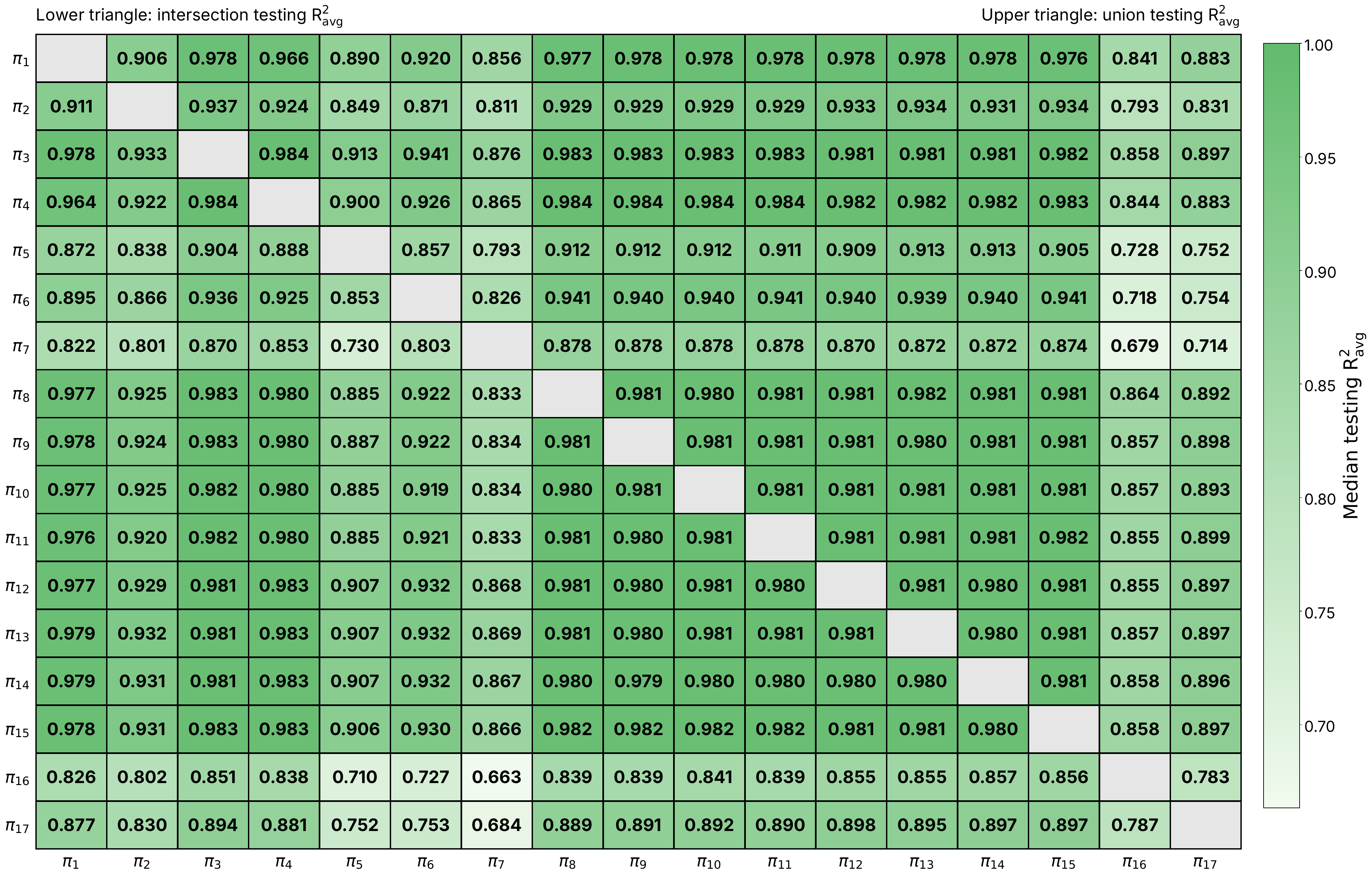}
        \caption{Testing median $\mathrm{R}^2_{\mathrm{avg}}$ scores.}
        \label{fig:pair_plot_intersection}
    \end{subfigure}

    \vspace{1em} % optional spacing between rows

    \begin{subfigure}[t]{0.8\textwidth}
        \centering
        \includegraphics[width=\linewidth]{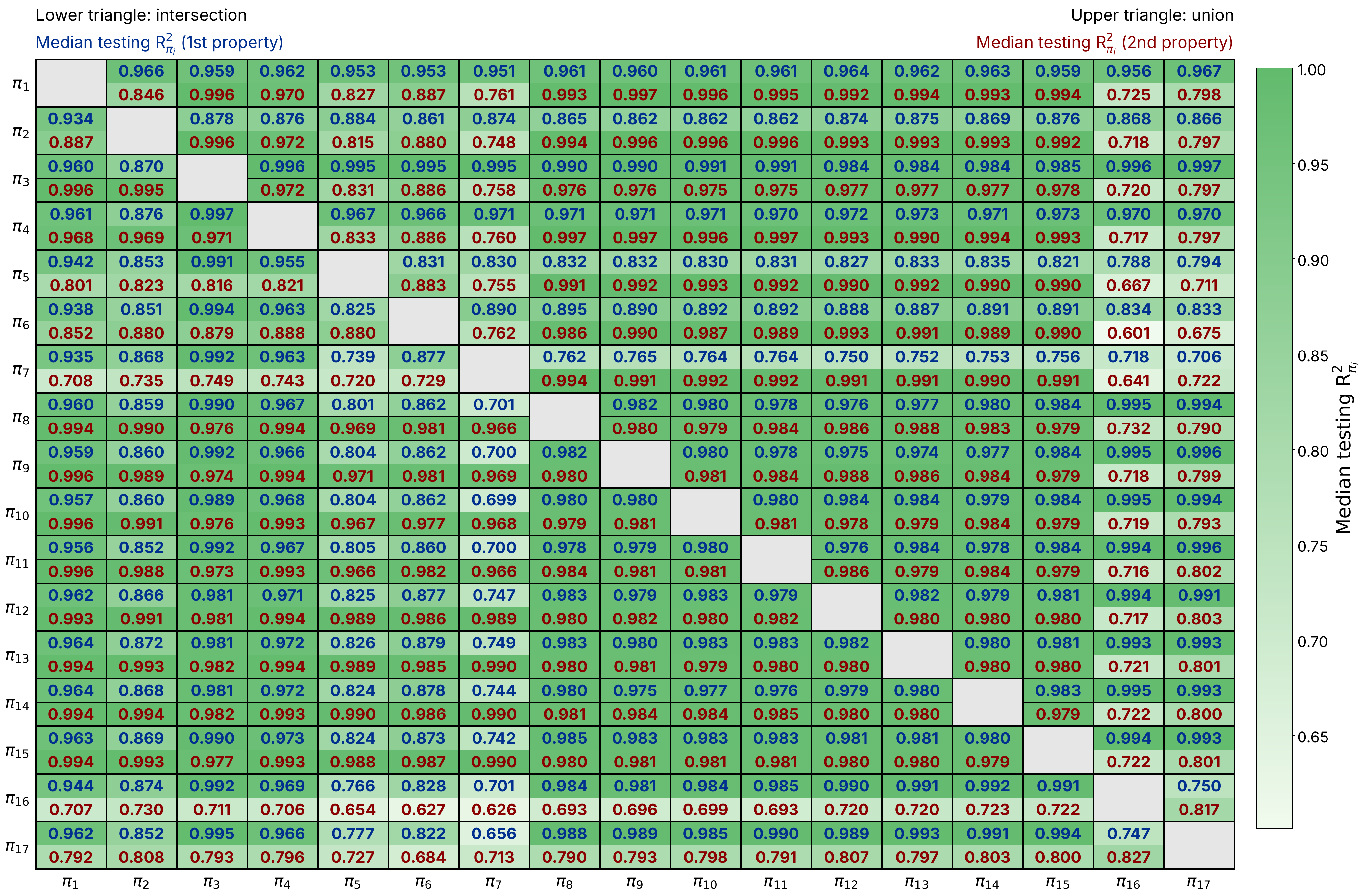}
        \caption{Testing $\mathrm{R}^2_{\pi_i}$ scores.}
        \label{fig:pair_plot_union}
    \end{subfigure}
    \caption{\textcolor{black}{(a) Testing median $\mathrm{R}^2_{\mathrm{avg}}$ scores of multi-output ANN
    models for property pairs using the intersection and union strategies;
    (b) Testing $\mathrm{R}^2_{\pi_i}$ scores of multi-output ANN models for
    property pairs using the intersection and union strategies, where the blue
    and red values correspond to the 1st and 2nd properties of each pair,
    respectively. In both figures, the lower and upper triangles show the
    intersection and union strategies, respectively.}}
    \label{fig:pair_heatmaps}
    
\end{figure}
\FloatBarrier

%%%%%%%%%%%%%%%%%%%%%%%%%%%%%%%%%%%%%%%%%%
\begin{figure}[!ht]
    \centering
    \begin{subfigure}[t]{0.8\textwidth}
        \centering
        \includegraphics[width=\linewidth]{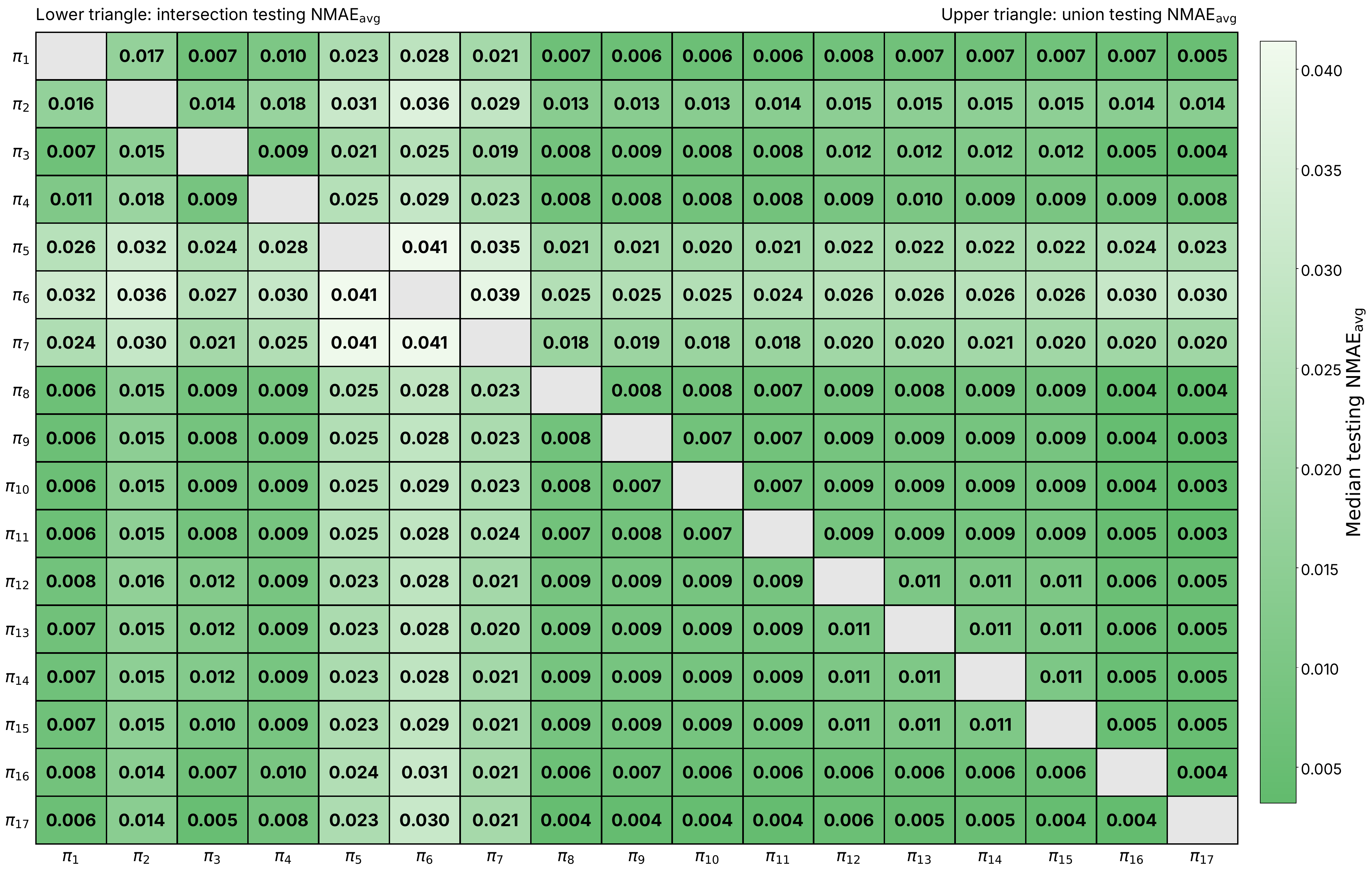}
        \caption{Testing $\mathrm{NMAE}_{\mathrm{avg}}$ scores.}
        \label{fig:NMAE_plot_avg}
    \end{subfigure}
     \vspace{1em} % optional spacing between rows
    \begin{subfigure}[t]{0.8\textwidth}
        \centering
        \includegraphics[width=\linewidth]{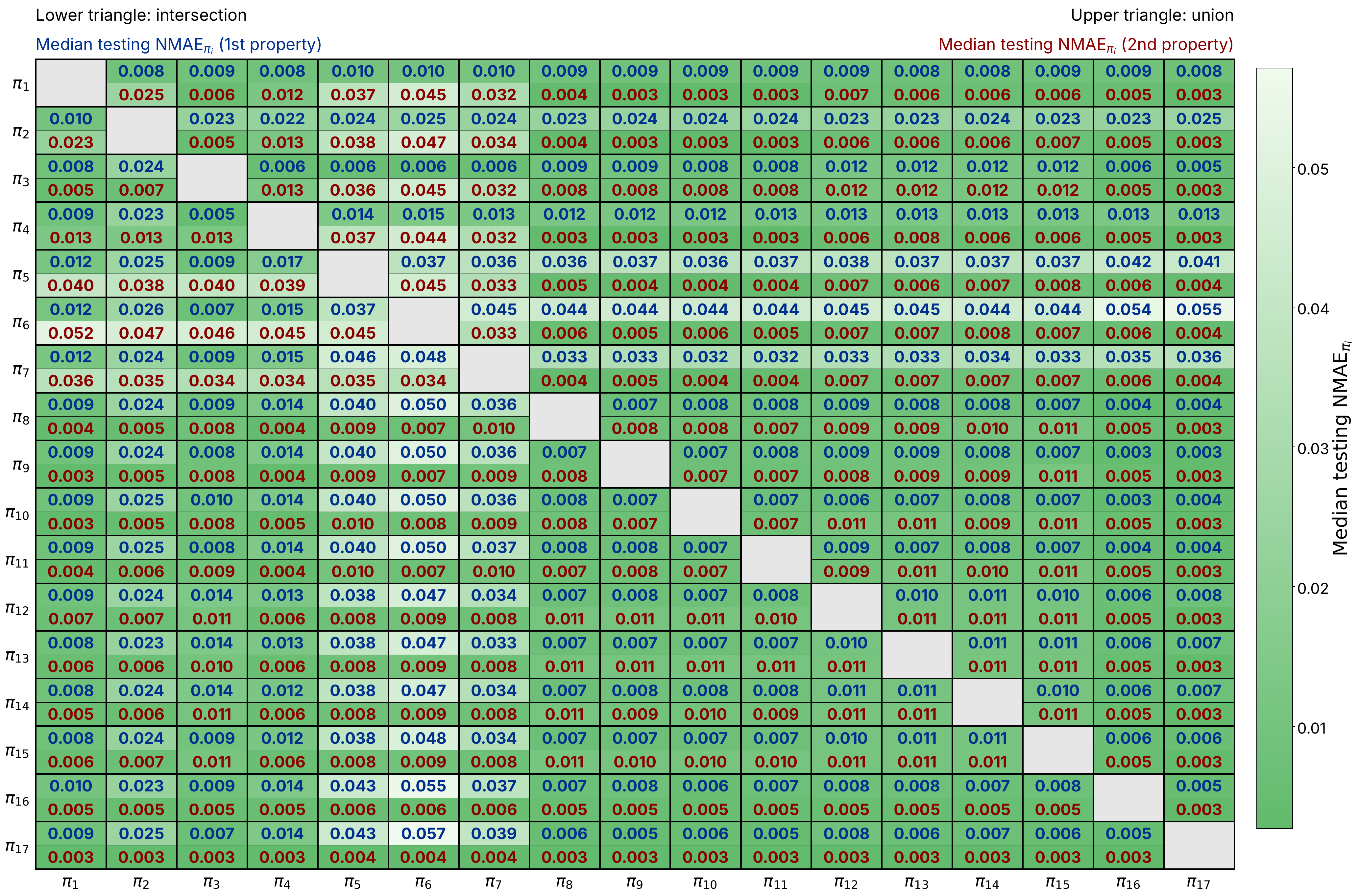}
        \caption{Testing $\mathrm{NMAE}_{\pi_i}$ scores.}
        \label{fig:NMAE_plot_individual}
    \end{subfigure}
    \caption{\textcolor{black}{(a) Testing $\mathrm{NMAE}_{\mathrm{avg}}$ scores of multi-output ANN
    models for property pairs using the intersection and union strategies;
    (b) Testing $\mathrm{NMAE}_{\pi_i}$ scores of multi-output ANN models for
    property pairs using the intersection and union strategies, where the blue
    and red values correspond to the 1st and 2nd properties of each pair,
    respectively. In both figures, the lower and upper triangles show the
    intersection and union strategies, respectively.}}
    \label{fig:NMAE_plot}
    
\end{figure}
\FloatBarrier
%%%%%%%%%%%%%%%%%%%%%%%%%%%%%%%%%%%%%%%%%%%%%%%%%%%%%
\begin{figure}[!p]
\centering

\vspace{6pt}

\includegraphics[width=0.92\columnwidth]{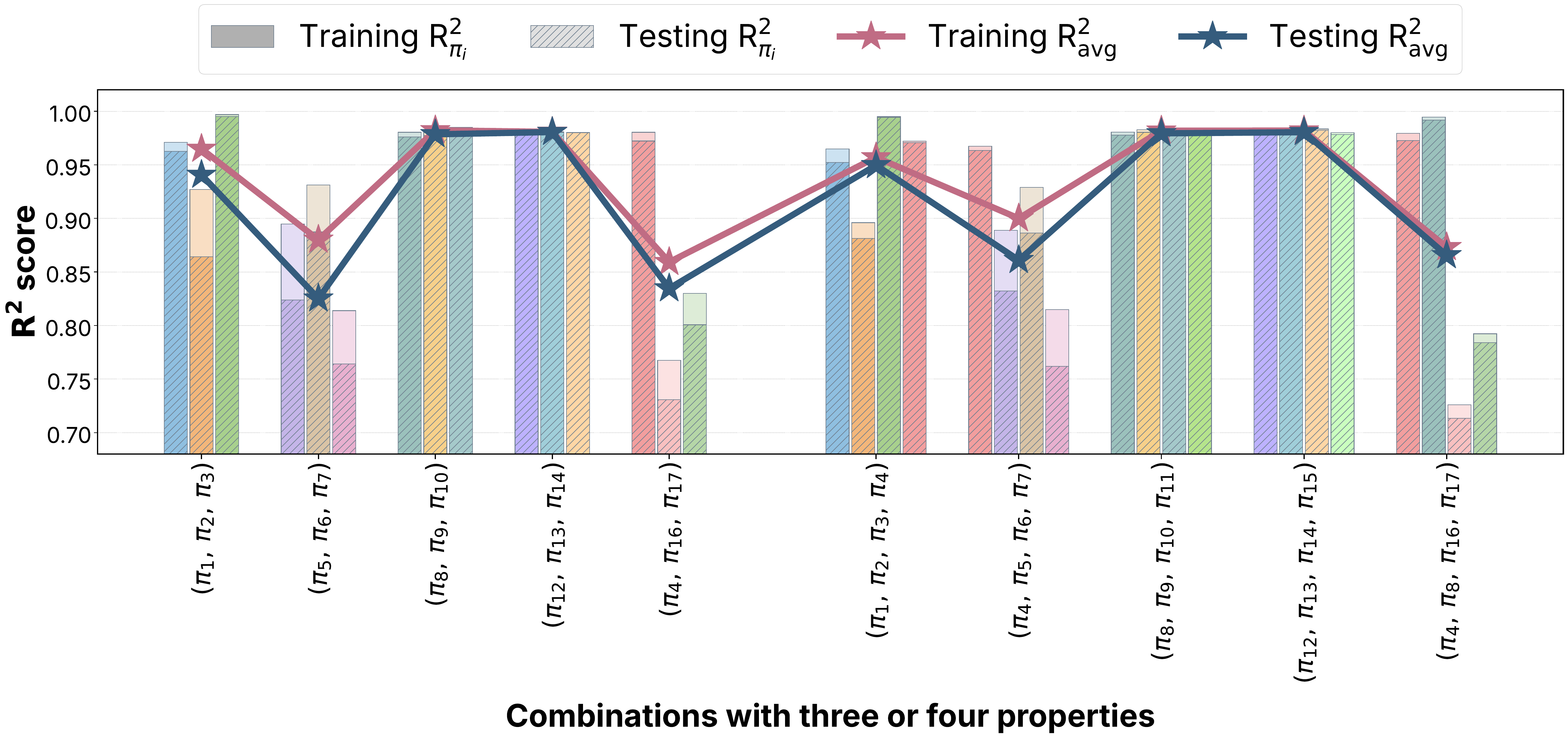}
\caption{\textcolor{black}{Training and testing median $\mathrm{R}^2_{\mathrm{avg}}$ and $\mathrm{R}^2_{\pi_i}$
scores of multi-output ANN models for triplets and quadruplets. The bars represent the training and testing $\mathrm{R}^2_{\pi_i}$ scores of the individual target properties, while the lines represent the corresponding training and testing $\mathrm{R}^2_{\mathrm{avg}}$ scores for each property combination.}}
\label{fig:triplets_plot}
\end{figure}

\FloatBarrier

\begin{figure}[!p]
\centering

\includegraphics[width=1\columnwidth]{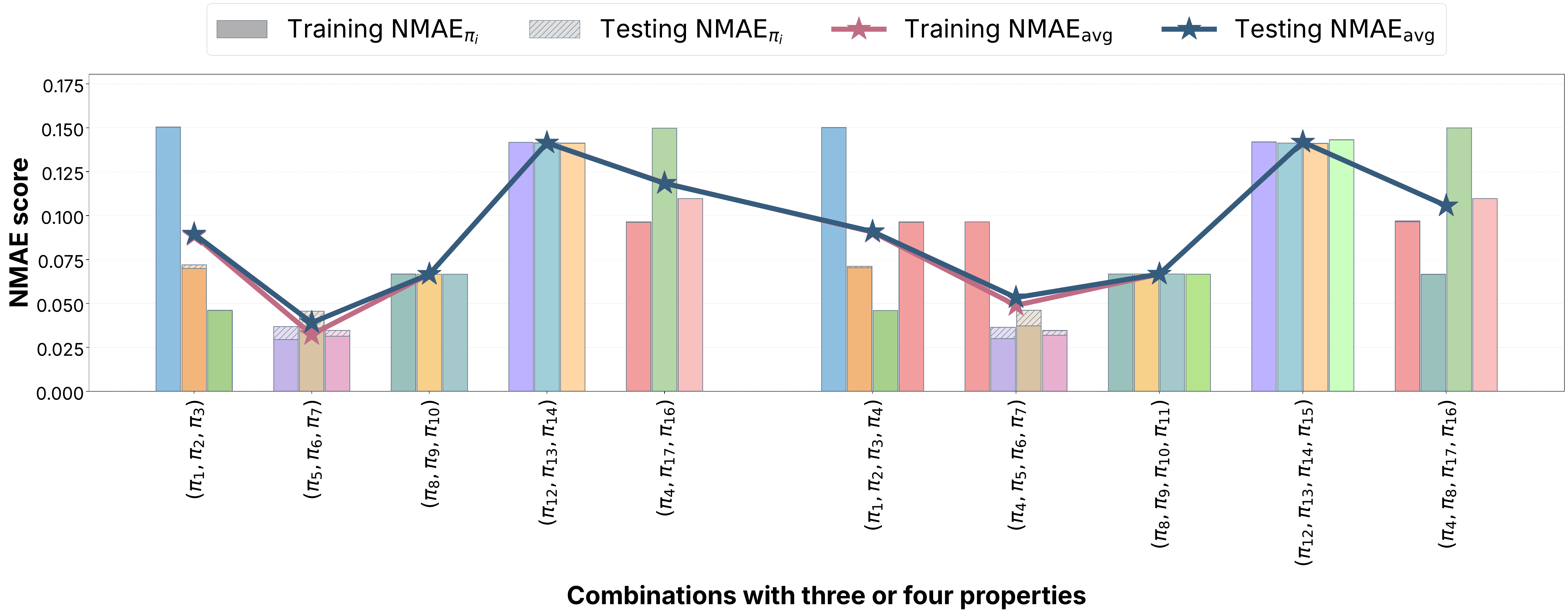}
\caption{\textcolor{black}{Training and testing $\mathrm{NMAE}_{\mathrm{avg}}$ and $\mathrm{NMAE}_{\pi_i}$ scores of  multi-output ANN models for triplets and quadruplets. The bars represent the training and testing $\mathrm{NMAE}_{\pi_i}$ values of the individual target properties, while the lines represent the corresponding training and testing $\mathrm{NMAE}_{\mathrm{avg}}$ values for each property combination.}}
\label{fig:triplets_plot2}
\end{figure}
%\vspace{4pt}

\begin{figure}[!p]
\includegraphics[width=1\columnwidth]{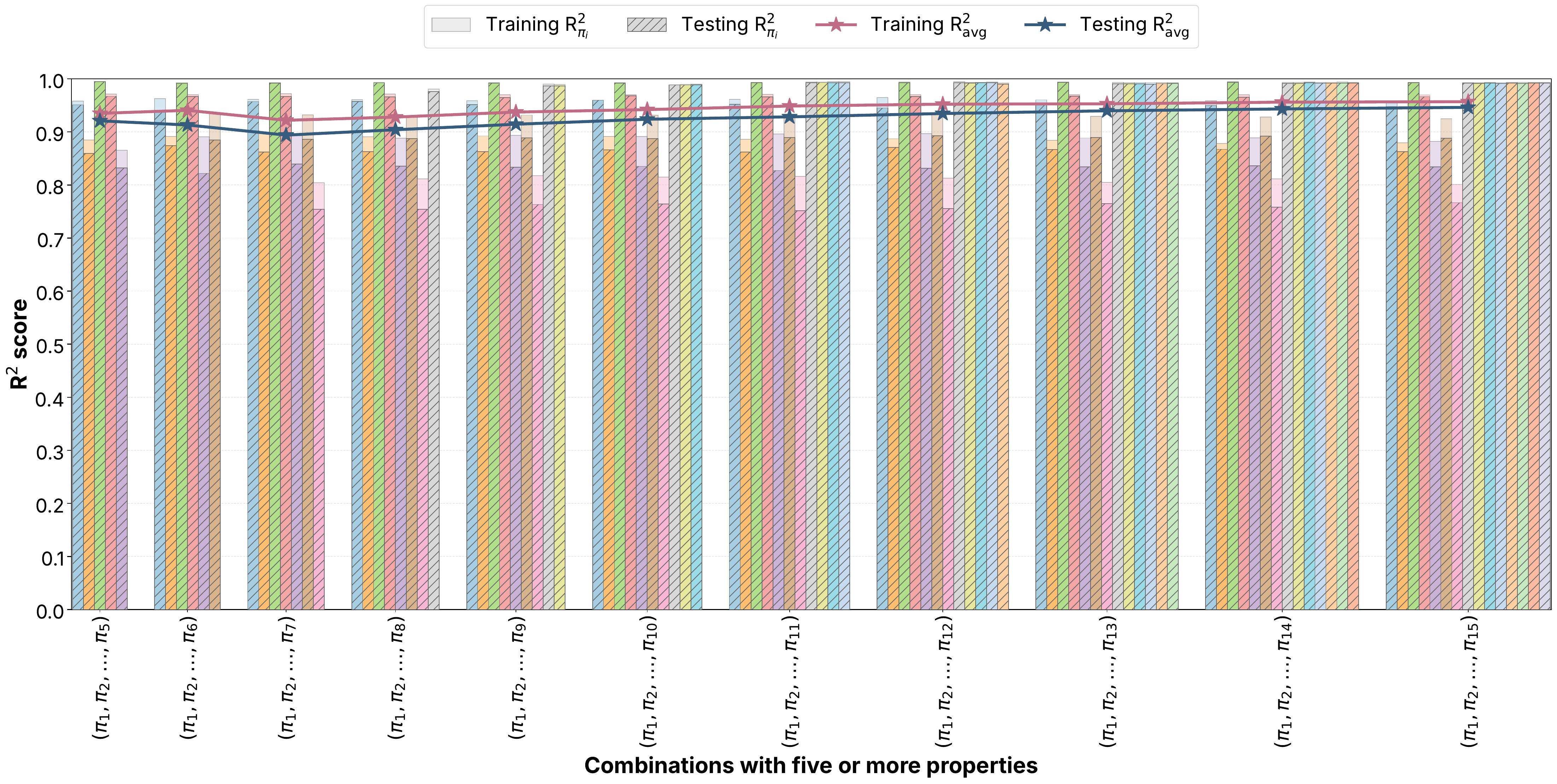}
\caption{\textcolor{black}{Training and testing median $\mathrm{R}^2_{\mathrm{avg}}$ and $\mathrm{R}^2_{\pi_i}$ scores of multi-output ANN models for combinations of size 5 to 15 target properties. The bars represent the training and testing $\mathrm{R}^2_{\pi_i}$ scores of the individual target properties, while the lines represent the training and testing $\mathrm{R}^2_{\mathrm{avg}}$ scores for each property combination.}}
\label{fig:five_property_bar_graph}
\end{figure}
%\vspace{4pt}
\begin{figure}[!p]
\includegraphics[width=1\columnwidth]{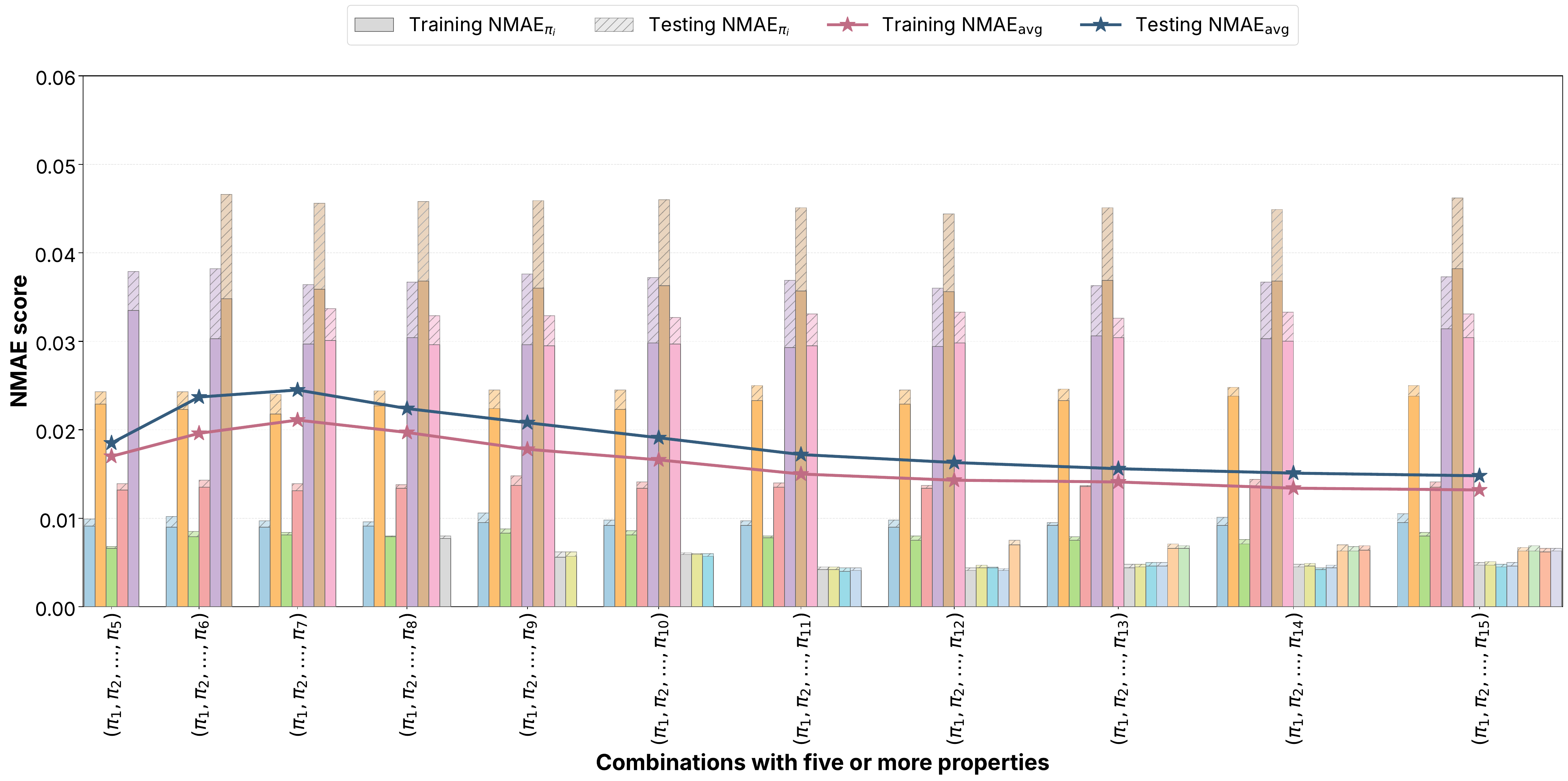}
\caption{\textcolor{black}{Training and testing $\mathrm{NMAE}_{\mathrm{avg}}$ and $\mathrm{NMAE}_{\pi_i}$
scores of multi-output ANN models for combinations of size 5 to 15 target properties. The bars represent the training $\mathrm{NMAE}_{\pi_i}$ values of the individual target properties, with hatched segments indicating the testing increment, while the lines represent the training and testing $\mathrm{NMAE}_{\mathrm{avg}}$ values for each property combination.}}
\label{fig:higher_order_NMAE_bar_graph}

\end{figure}

\FloatBarrier
%%%%%%%%%%%%%%%%%%%%%%%%%%%%%% 

\subsubsection{Comparison between single-property and multi-property results}
\label{subsec:comp}

We next compare the proposed multi-property prediction framework with the corresponding single-property ANN models in order to assess how much predictive performance changes when multiple target properties are learned jointly. The main question here is whether simultaneous prediction with a shared descriptor representation and a single multi-output ANN leads to a substantial loss of accuracy relative to predicting each property independently.

Fig.~\ref{fig:single_property_graph} compares the testing coefficient of determination $\mathrm{R}^2$ values obtained by the single-property ANN model~\cite{azam2021molecular} with those obtained by the proposed multi-property ANN framework. For each property $\pi_i$, the multi-property results are summarized by the maximum, minimum, and average testing $\mathrm{R}_{\pi_i}^2$ values over \textcolor{black}{all considered property combinations, including pairs and
higher-order combinations,} containing the property $\pi_i$.

Averaged over all properties, the testing $\mathrm{R}^2$  and $\mathrm{R}_{\pi_i}^2$ is 0.9404 for the single-property models~\cite{azam2021molecular} and \textcolor{black}{0.9172} for the multi-property models, respectively, indicating only a modest reduction in predictive performance when multiple properties are learned jointly. Moreover, the maximum testing $\mathrm{R}_{\pi_i}^2$  values obtained from the multi-property models are comparable to those of the corresponding single-target models. 
% and, for several properties, even exceed the single-target results. This is observed for $\pi_1$, $\pi_2$, $\pi_3$, $\pi_4$, $\pi_{13}$, $\pi_{14}$, and $\pi_{15}$.

The minimum testing $\mathrm{R}^2_{\pi_i}$ values show that some property combinations are more difficult to predict jointly than others and may therefore exhibit larger performance losses. Nevertheless, even these more challenging cases remain \textcolor{black}{within a reasonable predictive range.}
At the same time, the average and maximum values indicate that such degradation is not systematic across all combinations. These results suggest that the quality of joint prediction depends more on how well the selected properties can be represented within a shared descriptor set than on the number of target properties alone. The comparison therefore supports the suitability of the proposed model for simultaneous multi-property prediction across a broad range of property combinations.

\begin{figure}[!ht]
\centering
\includegraphics[width=0.99\columnwidth]{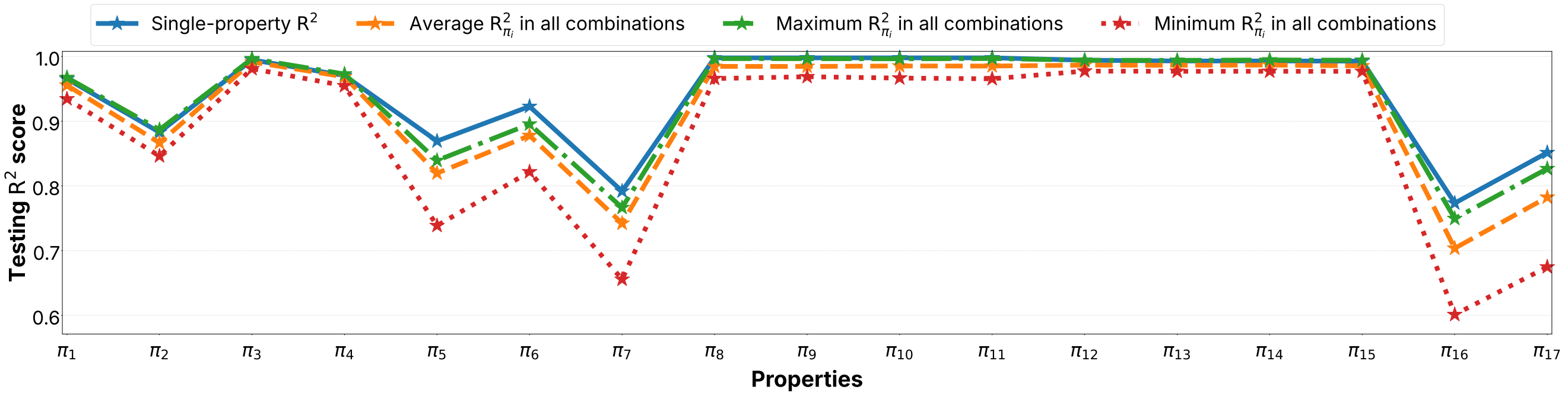}
\caption{Comparison of testing $\mathrm{R}^2$ scores for individual target properties
$\pi_i$ obtained by single-property ANN model~\cite{azam2021molecular} and the average, maximum, and minimum testing $\mathrm{R}^2_{\pi_i}$ scores obtained by the proposed model. }
%XXXXFor each property $\pi_i$, the figure shows the testing $\mathrm{R}^2$ score obtained from the independently trained single-property ANN model, together with the average, maximum, and minimum testing $\mathrm{R}^2_{\pi_i}$ scores obtained for the same property across all multi-property combinations  in which it appears.}
\label{fig:single_property_graph}
\end{figure}
\FloatBarrier
%%%%%%%%%%%%%%%%%%%%%%%%%%%%%%%%%%%%%%%
%%%%%%%%%%%%%%%%%%%%%%%%%%%%%%%%%%%%%%%%%%

\subsection{Inference phase results}
\label{sec:ER phase2}

We next evaluate the inverse-design phase of the proposed framework, in which the multi-output ANN selected in the prediction phase is embedded into the MILP-based inference model to infer chemical graphs satisfying multiple prescribed target-property constraints simultaneously. 
We selected combinations involving 2--15 properties by successively adding properties for which high prediction scores were obtained (details given in the Supplementary File S4). 
For each selected combination, 
MILP formulations were constructed for seven benchmark 
seed-graph instances ($I_a$, $I_b^1$, $I_b^2$, $I_b^3$, $I_b^4$, $I_c$, 
and $I_d$)~\cite{zhu2022method}, and solved these formulations by using {CPLEX} version 12.10.
The complete inference results are provided in Supplementary Files~S4 and S5. Supplementary File~S4 reports, for each tested instance, the prescribed property intervals ($\underline{y}_i^{*}$ and $\overline{y}_i^{*}$), the numbers of variables (\#Var) and constraints (\#Con), the predicted property values ($\hat{y}_i$) of the inferred molecule, and the solving time. The inferred chemical graphs for the 14- and 15-property combinations are shown in Figs.~\ref{fig:pair-graphs2} and~\ref{fig:pair-graphs}, respectively, while those for the remaining combinations are provided in Supplementary File~S5.

For all feasible instances reported in this study, the inferred compounds satisfy the prescribed target-property intervals. This confirms that the multi-output ANN can be embedded into the MILP-based inference model without losing the optimality and exactness under the learned model.

Figs.~\ref{fig:MILP_va} and~\ref{fig:MILP} summarize the computational behavior of the inference phase. As shown in Fig.~\ref{fig:MILP_va}, the MILP formulation sizes remain relatively stable as the number of simultaneously inferred target properties increases from 2 to 15 properties, with roughly 6,000--18,000 variables and 8,000--13,000 constraints across the tested seed-graph instances. Thus, increasing the number of target properties does not lead to a proportional increase in formulation size; the main variation in MILP size is instead associated with the underlying seed-graph instance.

The solving-time behavior in Fig.~\ref{fig:MILP} is less uniform. In contrast to the relatively stable formulation sizes, the solving times vary substantially across both property combinations and seed-graph instances, and do not increase monotonically with the number of target properties.  A comparison of Figs.~\ref{fig:MILP_va} and~\ref{fig:MILP} further shows that solving time is not determined solely by formulation size, since instances with similar numbers of variables and constraints can require substantially different runtimes. These observations suggest that the practical difficulty of the inference task depends more strongly on the interaction between the prescribed property constraints and the seed-graph structure than on the number of target properties or the MILP size alone. Nevertheless, all feasible instances were solved within practical time limits, with a maximum solving time of about 1,046 seconds and the largest 15-property combination solved in 18--459 seconds.

These results show that the proposed framework remains practically applicable across a wide range of multi-property inference tasks. In particular, the experiments demonstrate that extending the inference model from a single property to as many as 15 simultaneous target properties does not inherently make the formulation size unstable or the solving behavior progressively more difficult.

%%%%%%%%%%%%%%%%%%%%%%%%%%%%%%%%%%%%%%%%%%%%%%%%%
%%%%%%%%%%%%%%%%%%%%%%%%%%%%%%%%%%%%%%%%%%%%%%%%%%%
\begin{figure}[H]
    \centering
    \includegraphics[width=1.0\textwidth]{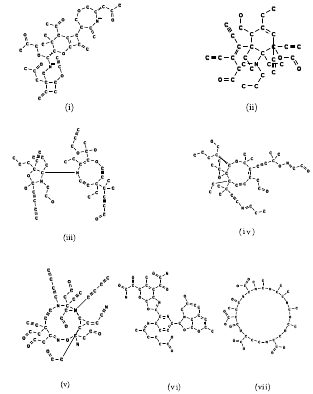}
    \caption{Inferred chemical graphs for the 14-property combination $(\pi_1,\pi_2,\ldots,\pi_{14})$. The inferred graphs correspond to (i) instance~$I_a$; (ii) instance~$I_b^1$; (iii) instance~$I_b^2$; (iv) instance~$I_b^3$; (v) instance~$I_b^4$; (vi) instance~$I_c$, and (vii) instance~$I_d$.}
	\label{fig:pair-graphs2}

\end{figure}

\begin{figure}[H]
    \centering
    \includegraphics[width=1.0\textwidth]{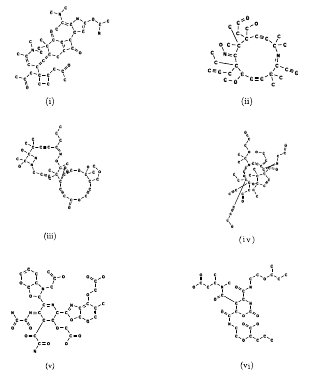}
    \caption{Inferred chemical graphs for the 15-property combination $(\pi_1,\pi_2,\ldots,\pi_{15})$. The feasible inferred graphs correspond to (i) instance~$I_a$; (ii) instance~$I_b^1$; (iii) instance~$I_b^2$; (iv) instance~$I_b^4$; (v) instance~$I_c$; and (vi) instance~$I_d$; instance~$I_b^3$ was infeasible.}
	\label{fig:pair-graphs}

\end{figure}

\begin{figure}[H]
    \centering
    \includegraphics[width=0.98\textwidth]{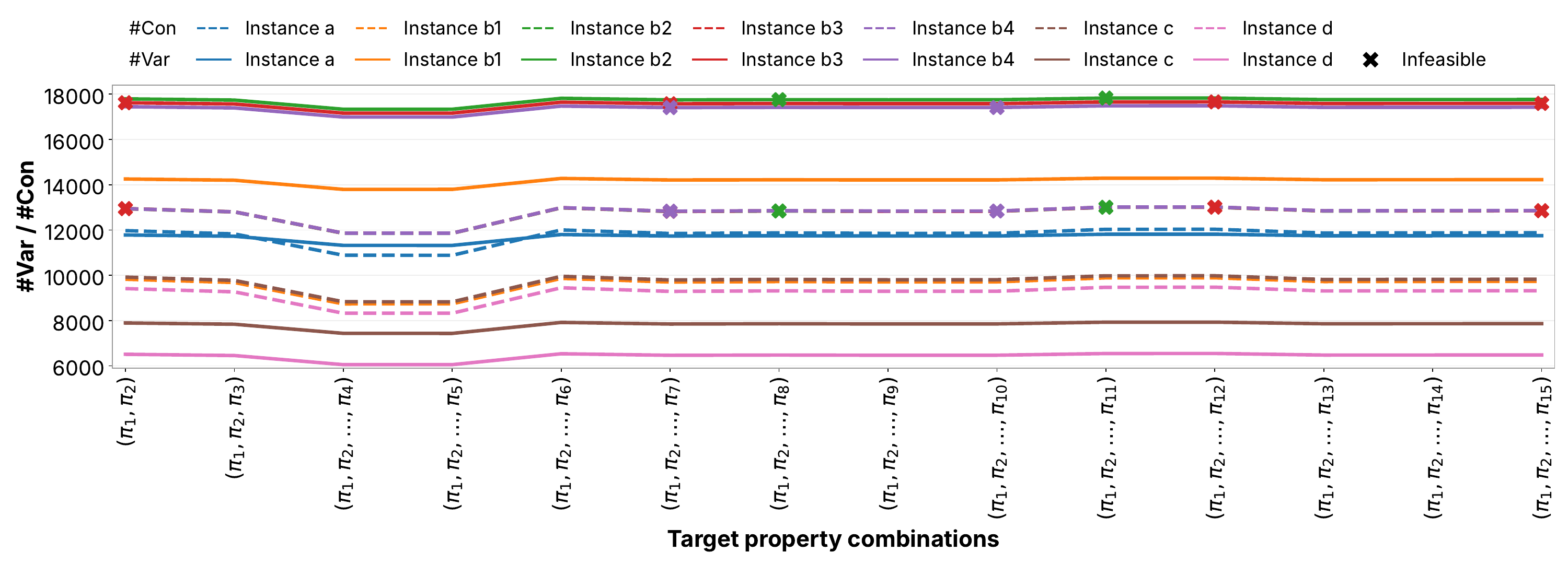}
    \caption{MILP formulation sizes for the seed-graph instances $I_a$, $I_b^1$, $I_b^2$, $I_b^3$, $I_b^4$, $I_c$, and $I_d$ across property combinations ranging from pairs to 15 target properties, where the sizes of the infeasible formulations are depicted by crosses.  }
    %XXXThe solid and dashed lines represent the number of variables (\#Var) and constraints (\#Con), respectively, while black cross markers indicate infeasible instances.}
    \label{fig:MILP_va}
\end{figure}

\begin{figure}[H]
    \centering
    \includegraphics[width=0.98\textwidth]{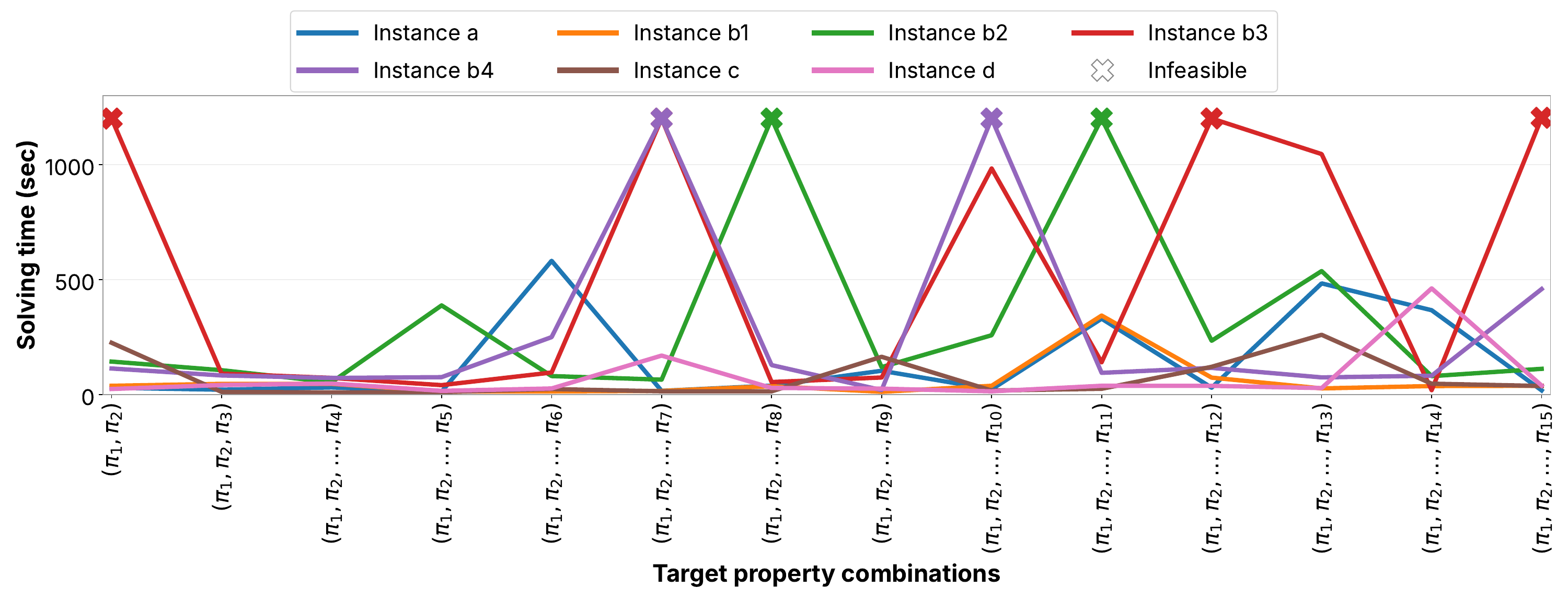}
    \caption{MILP solving times for the seed-graph instances $I_a$, $I_b^1$, $I_b^2$, $I_b^3$, $I_b^4$, $I_c$, and $I_d$ across property combinations ranging from pairs to 15 target properties, where the computation time for the infeasible formulations is depicted by crosses.
    } %The solving time is reported in seconds, and black cross markers indicate the time of infeasible instances.}
    \label{fig:MILP}
\end{figure}

%%%%%%%%%%%%%%%%%%%%%%%%%%%%%%%%%%%%%%%%

			%\newpage	

\section{Conclusion}
\label{CR}
This paper proposed an ANN-MILP-based framework for simultaneous multi-property inverse molecular design. Motivated by the observation that multiple physicochemical properties of a molecule arise from a shared underlying structure, the framework combines a compact shared descriptor representation, a single multi-output ANN for joint property prediction, and an MILP-based inference model for constructing optimal and exact chemical graphs satisfying multiple target-property constraints under the learned model.

The experimental results provide consistent evidence for the effectiveness of the proposed framework. On 10,000 randomly selected molecules from QM9, we examined 157 diverse property combinations of size up to 15 over 17 target properties. Across these settings, the descriptor-selection procedure consistently produced compact shared representations, with 15--50 descriptors sufficient to support joint modeling, and most larger combinations requiring around 50 descriptors. 
The corresponding multi-output ANN models remained relatively moderate, with up to seven hidden layers sufficient for the majority of the tested combinations.
In terms of predictive performance, the proposed framework maintained strong accuracy across almost all tested combinations. \textcolor{black}{The average testing $\mathrm{R}^2_{\mathrm{avg}}$ over all combinations was 0.9172}, which is close to the corresponding single-property average of 0.9404. This indicates that simultaneous prediction through a compact shared descriptor representation and a single multi-output ANN incurs only a small loss in accuracy overall, and in some combinations even yields higher individual-property scores than the corresponding single-property models.

{
The inference experiments further show that the trained predictor can be embedded into the MILP-based inverse-design framework to infer molecular graphs satisfying multiple prescribed target-property constraints simultaneously. The MILP formulation size remained relatively stable as the number of target properties increased, and the feasible instances were solved in practical time, with all reported feasible cases solved within 1,046 seconds and the largest tested combination solved in 18--459 seconds. At the same time, the solving time did not increase monotonically with either the number of target properties or the MILP size, suggesting that practical difficulty is governed more by the interaction between the target constraints and the structural search space than by the number of target properties or the problem size \textcolor{black}{alone.}
}

It is left as \textcolor{black}{future work} to identify which descriptors are most crucial in producing compact shared representations across multiple target properties. Such an analysis may provide deeper insight into why relatively small descriptor sets remain effective even for larger property combinations. Another direction is to understand the variation in predictive performance across properties and combinations. This includes why some properties are predicted more accurately than others, why a small number of property pairs remain difficult to model jointly, and why the accuracy of the same property can fluctuate across different multi-property settings \textcolor{black}{using the graph-theoretic descriptors}. Clarifying these patterns may help explain how the joint representability of properties depends on the shared descriptor set and on the composition of the target-property combination. It would also be valuable to study more systematically the causes of non-monotonic solving-time behavior and the role of infeasible instances in the inference phase. In addition, the current model-based guarantees could be complemented by independent validation of the predicted properties of inferred compounds through external validation procedures.
\textcolor{black}{Another natural direction for future work is to evaluate the proposed framework on additional multi-property regression benchmarks, such as QM7b, QM8, Alchemy, QMugs, and the Biogen ADME dataset, and to explore its extension to benchmark classification datasets such as Tox21, ToxCast, and PCBA. Such efforts would help assess the generality and robustness of the framework across different molecular domains, property distributions, and prediction settings.}

%\subsection*{Contribution}
%XXXXXXXX
\subsection*{Data Availability}
Supplementary files, source codes and the data used in this research are available at \url{https://github.com/ku-dml/mol-infer/tree/master/Multi-property_ANN_MILP}.
%Supplementary files S1, S2, S3, S4 and S5 are available at XXXX

\subsection*{Acknowledgment} 
This work was partially supported by JSPS KAKENHI Grant Numbers
JP22H00532, JP25K24374, and JP26KF0066.

\subsection*{Competing interests} The authors declare no competing interest.
\bibliographystyle{unsrt}
\bibliography{references}

%\newpage
		
\end{document}